\documentclass[letterpaper]{article}
\usepackage{prism-preprint}
\nocopyright
\usepackage[hyphens]{url}
\usepackage{graphicx}
\usepackage{natbib}
\usepackage{chapterbib}
\usepackage{caption}
\usepackage{algorithm}
\usepackage{algorithmic}
\usepackage{amsmath,amssymb}
\DeclareMathOperator*{\argmin}{arg\,min}
\usepackage{stmaryrd}
\usepackage{newfloat}
\usepackage{listings}
\DeclareCaptionStyle{ruled}{labelfont=normalfont,labelsep=colon,strut=off}
\floatstyle{ruled}
\newfloat{listing}{tb}{lst}{}
\floatname{listing}{Listing}

\usepackage{booktabs}
\usepackage{multirow}
\usepackage{colortbl}
\definecolor{LightBlue}{RGB}{235,245,255}
\definecolor{MediumBlue}{RGB}{210,230,250}
\definecolor{DarkBlue}{RGB}{185,215,245}

\definecolor{cvprblue}{rgb}{0.21,0.49,0.74}
\usepackage[colorlinks=true,allcolors=cvprblue,hyperfootnotes=false]{hyperref}
\usepackage{cleveref}
\crefname{equation}{Eq.}{Eqs.}
\crefname{figure}{Fig.}{Figs.}
\Crefname{figure}{Fig.}{Figs.}
\crefname{subsection}{Sec.}{Secs.}
\Crefname{subsection}{Sec.}{Secs.}
\crefname{table}{Table}{Tables}
\Crefname{table}{Table}{Tables}

\title{PRISM: Prompt-Queried Rotation-Equivariant Representations for Outdoor Point Cloud Registration under Large Rotations}
\author{
    Guohao Peng\textsuperscript{\rm 1}\equalcontrib,
    Yichen Zhou\textsuperscript{\rm 1}\equalcontrib\thanks{Corresponding author: yichen003@e.ntu.edu.sg.},
    Heshan Li\textsuperscript{\rm 1},
    Zhipeng Gu\textsuperscript{\rm 1},
    Yanpu Yun\textsuperscript{\rm 1},\\
    Yuanzhe Wang\textsuperscript{\rm 2},
    Yufeng Yue\textsuperscript{\rm 3},
    Danwei Wang\textsuperscript{\rm 1}
}
\affiliations{
    \textsuperscript{\rm 1}Nanyang Technological University\quad
    \textsuperscript{\rm 2}Shandong University\quad
    \textsuperscript{\rm 3}Beijing Institute of Technology\\[3pt]
    {\small\fontfamily{pcr}\selectfont Project Page:\hspace{1.2em}%
     \href{https://ea510chan.github.io/PRISM}{https://ea510chan.github.io/PRISM}}
}

\begin{document}
\pagestyle{plain}
\thispagestyle{plain}

\maketitle

\begin{abstract}
Large-rotation outdoor point cloud registration is a critical yet challenging problem for autonomous driving, long-term localization, loop closure, and large-scale mapping, where LiDAR scans may be captured from substantially different viewpoints without a reliable initial pose. In such scenarios, severe rotational discrepancies, sparse long-range geometry, partial overlap, and repetitive outdoor structures jointly make correspondence mining and pose estimation highly unstable. To address these challenges, we propose PRISM, a prompt-queried representation learning framework for robust outdoor point cloud registration under large rotations. PRISM introduces a Prompt-Queried Aggregation module to selectively capture salient intra-patch geometry and construct rotation-aware patch representations. Based on these representations, a Multi-scale Hypothesis Proposer generates pose hypotheses from global, patch, and point levels, combining global geometric consistency with local rotation equivariance. Finally, a Super-Resolution Refinement strategy reconstructs sub-voxel correspondences from original-resolution geometry for high-fidelity pose estimation.
Experiments on KITTI and nuScenes demonstrate that PRISM consistently outperforms state-of-the-art methods, with particularly pronounced gains on the large-rotation benchmarks LaRotKITTI and LaRotNuScenes.
Code is available at: \url{https://ea510chan.github.io/PRISM}.
\end{abstract}

\begin{figure}[t]
    \centering
    \includegraphics[trim={0.0cm 2.8cm 0.0cm 0cm},clip,page=1, width=0.98\linewidth]{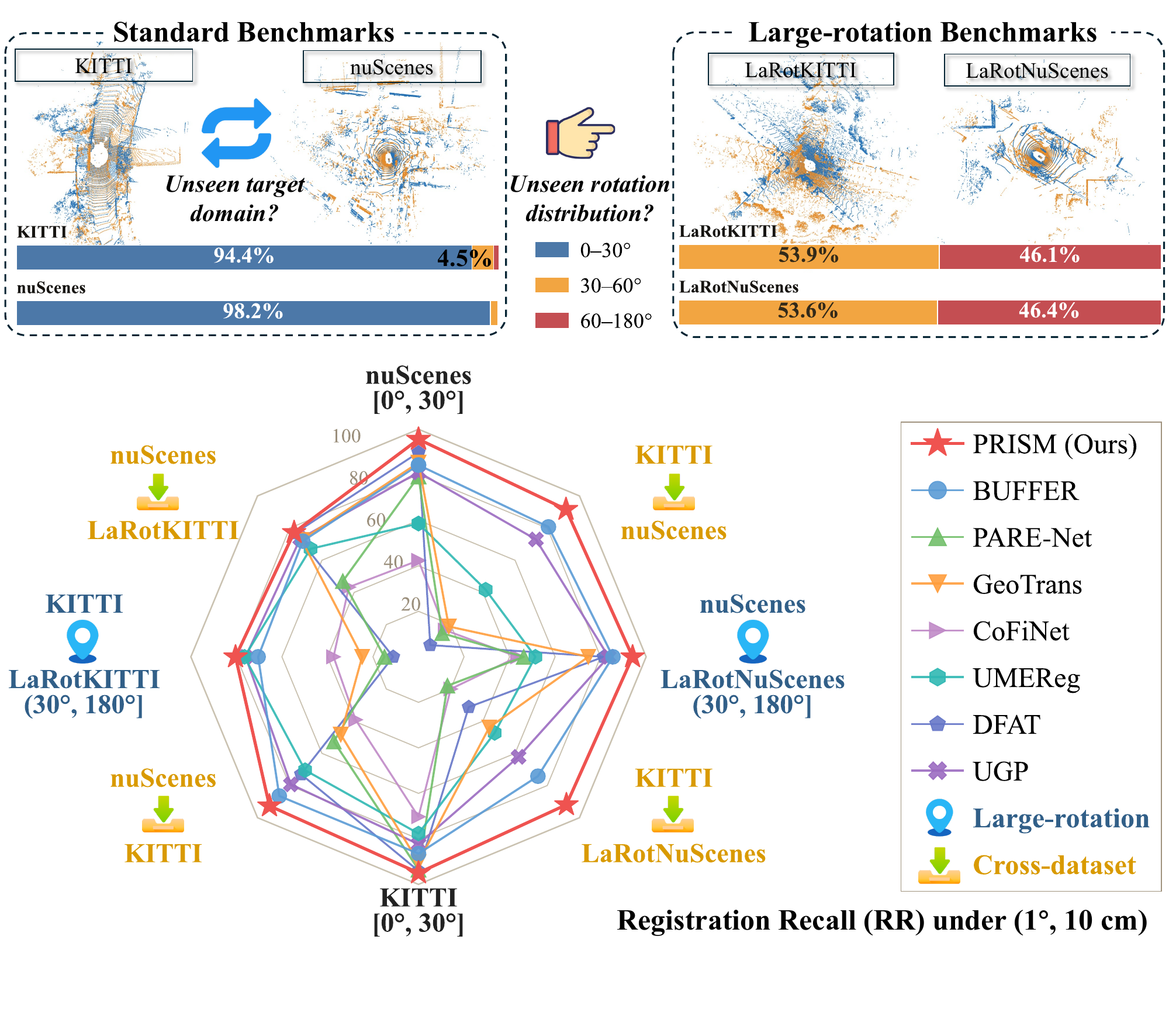}

    \caption{Registration recall (RR, \%) across eight settings spanning in-domain evaluation, cross-dataset transfer, and large-rotation generalization. PRISM achieves the highest RR in all eight settings, demonstrating robust generalization under both domain shifts and large relative rotations.}
    \vspace{-6pt}
\end{figure}

\section{Introduction}

Point Cloud Registration (PCR) in global relocalization~\cite{cadena2017slam, yin2024slamloc}, reverse-route traversal~\cite{garg2018lost}, and multi-session map merging~\cite{wei2025lamm,yu2023multisession} often involves scans captured from substantially different viewpoints, where large relative rotations induce significant coordinate and feature discrepancies between corresponding points or patches, causing incorrect alignments and registration failures.

However, the need for robustness to large rotations remains largely overlooked, with most existing methods trained or evaluated only under limited rotation ranges, typically below 30°.
The widely used KITTI benchmark is dominated by small-rotation pairs, with only about 5\% of pairs exceeding $30^\circ$ in both the training and test splits.
This benchmark bias leaves robustness to large rotations insufficiently assessed.
To address this limitation, we construct LaRotKITTI and LaRotNuScenes as two challenging benchmarks for evaluating off-the-shelf large-rotation generalization under the standard KITTI/nuScenes training protocols.

Beyond this benchmark bias, recent learning-based registration methods
typically adopt a two-stage paradigm, first establishing correspondences between superpoint patches and then estimating the transformation from fine-grained point correspondences.
Despite their effectiveness,
these methods have several inherent design limitations that hinder their
robustness to large rotations and their ability to meet stringent accuracy requirements.
\textbf{First, }superpoint matching primarily relies on rotation-invariant features, which do not preserve rotation-dependent geometric information useful for relative rotation estimation.
Additionally, superpoint centroids are often derived from voxel-based sampling, while their features are aggregated from spatially non-identical local neighborhoods,
introducing inherent geometric and feature discrepancies between corresponding superpoints.
\textbf{Second,} pose hypotheses are often generated solely from point-level correspondences, making them vulnerable to local noise and correspondence outliers.
Moreover, they do not consider global structural consistency.
\textbf{Third,} fine-grained matching is typically performed on voxel-downsampled rather than original-resolution points for efficiency, where the quantization offsets compromise geometric fidelity and limit pose accuracy.

Motivated by these observations, we propose PRISM, a robust outdoor point cloud registration framework with prompt-queried rotation-equivariant representations.
Specifically, PRISM introduces a Prompt-Queried Aggregation (PQA) module that employs learnable prompts to selectively capture salient intra-patch geometry.
PQA yields robust patch representations in both feature and coordinate spaces while suppressing the influence of noisy or non-overlapping points.
Building on these representations, a Multi-scale Hypothesis Proposer (MHP) generates complementary pose hypotheses at the global, patch, and point levels.
The global-level hypothesis exploits structural consistency across matched superpoint anchors, the patch-level hypothesis leverages rotation-equivariant local geometry, and the point-level hypothesis retains fine-grained geometric precision.
Finally, a Super-Resolution Refinement (SRR) strategy recovers sub-voxel geometric details via dual interpolation, producing super-resolution correspondences for accurate pose refinement without dense feature extraction at the original resolution.

Experiments on KITTI and nuScenes, together with their large-rotation extensions LaRotKITTI and LaRotNuScenes, demonstrate the effectiveness of PRISM and its robust generalization to large rotations under standard training protocols.
Notably, PRISM maintains high registration accuracy and low pose errors under extreme rotations and stringent thresholds, whereas existing methods suffer substantial degradation.
Overall, our contributions are summarized as follows:
\begin{itemize}
    \item We propose the PRISM framework to learn a prompt-queried rotation-equivariant representation for robust outdoor registration under challenging large rotations.
    \item A Prompt-Queried Aggregation (PQA) module is proposed. It introduces learnable prompts to selectively capture salient local geometry into reliable representations.
    \item A Multi-scale Hypothesis Proposer (MHP) is designed to generate
    pose hypotheses across three levels of granularity, leveraging both global consistency and local rotation-equivariance of prompt-queried patch representations.
    \item A Super-Resolution Refinement (SRR) is proposed to reconstruct super-resolution alignment, achieving high-fidelity pose refinement with computational efficiency.
\end{itemize}

\section{Related Work}

For reliable correspondence mining, early attempts~\cite{ bai2020d3feat,huang2021predator, ao2021spinnet, ao2023buffer} focus on detecting repeatable keypoints,
while keypoint-free methods~\cite{choy2019fcgf, yu2021cofinet, qin2022geometric} consider all potential point matches.
CoFiNet~\cite{yu2021cofinet} introduces a coarse-to-fine framework, generating correspondences at superpoint and fine-grained levels.
Several works~\cite{qin2022geometric, yu2023RoITr, chen2024DCATr, fu2025DFAT} enhance superpoint matching with advanced attention mechanisms. GeoTransformer~\cite{qin2022geometric} introduces self-attention layers to capture global relationships in feature and spatial domains.
However, these methods overlook the global consistency and local rotation-equivariance between patches.
Our PRISM
selectively extracts salient intra-patch geometry and exploits its rotation-equivariant property, yielding reliable patch representations for direct global and patch-wise pose estimation.

For pose estimation,
recent methods~\cite{chen2024DCATr,yao2024pare,fu2025DFAT} adopt the Local-to-Global Registration (LGR) paradigm~\cite{qin2022geometric}, which generates pose hypotheses from local correspondences and verifies them against global correspondences.
PARE-Net~\cite{yao2024pare} further introduces point-level rotation-equivariant features to generate pose hypotheses from individual correspondences.
Nevertheless, these methods rely primarily on local evidence without exploiting cross-scale geometric consistency and thus remain vulnerable to rotation-induced mismatches and local noise.
To address these limitations,
our PRISM
constructs complementary pose hypotheses
by jointly exploiting global geometric consistency, patch-level rotation equivariance, and point-level rotation equivariance.

In addition, most existing methods~\cite{qin2022geometric,yao2024pare,zeng2025ugp} perform pose refinement on voxel-downsampled points to reduce computational overhead.
The resulting quantization offsets compromise the geometric fidelity of correspondences and limit the pose accuracy,
particularly in large-scale outdoor scenes.
Our PRISM addresses this limitation through feature and coordinate interpolation
to reconstruct sub-voxel correspondences, thereby enabling efficient and high-fidelity pose refinement.

Although a few methods~\cite{yu2023RoITr,yu2024riga,yao2024pare} are designed to handle arbitrary relative rotations, their evaluations remain largely confined to synthetic object-level datasets~\cite{Wu2015modelnet40} or indoor scenes~\cite{zeng20173dmatch}, leaving their generalization to outdoor scenes underexplored.
UMERegRobust~\cite{haitman2024umeregrobust} introduces outdoor benchmarks containing numerous large-rotation training pairs, thereby assessing robustness in an in-distribution setting rather than off-the-shelf generalization from a predominantly small-rotation training distribution.
In contrast, we construct LaRotKITTI and LaRotNuScenes as test-only benchmarks under the standard training protocols, enabling systematic evaluation of large-rotation generalization without large-rotation-specific retraining.

\begin{figure*}[t]
    \centering
    \includegraphics[trim={0.2cm 4cm 0.2cm 4cm},clip,page=1, width=\linewidth]{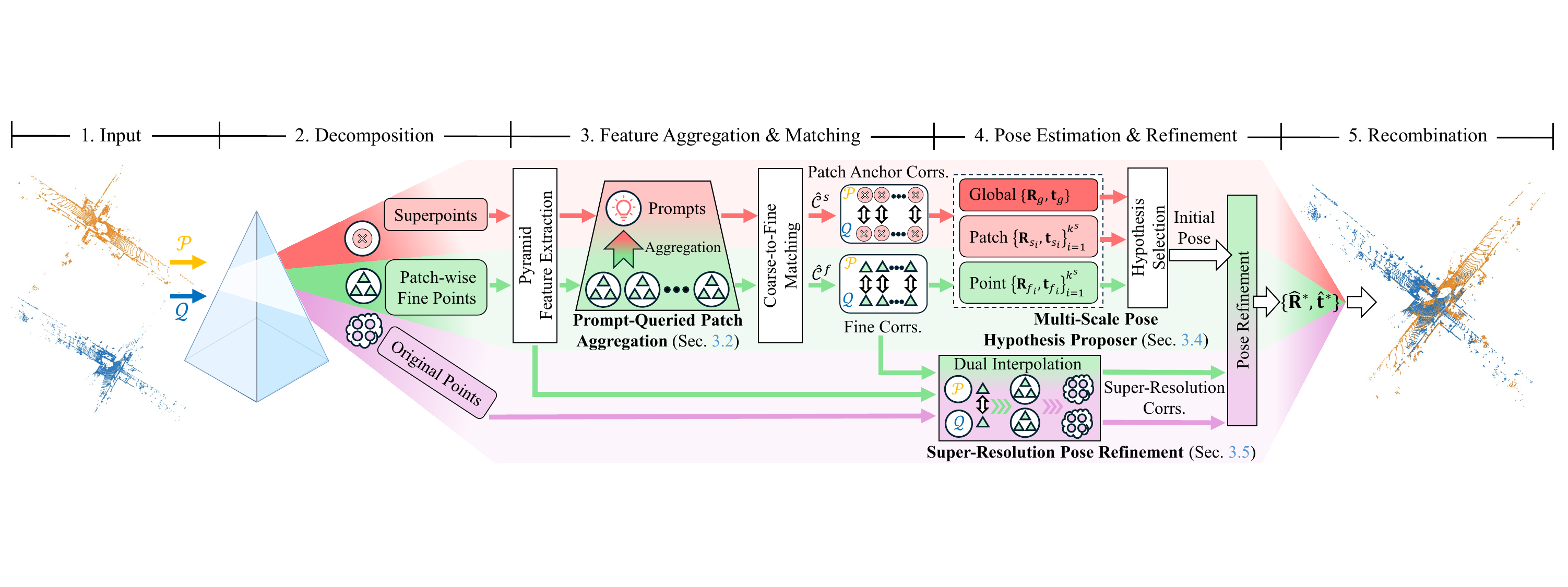}
    \caption{Overview of the PRISM framework.
    The prompt-queried patch aggregation introduces learnable prompts to extract informative intra-patch geometry. The multi-scale pose hypothesis proposer generates pose hypotheses across three levels of granularity. The super-resolution pose refinement reconstructs super-resolution correspondences for final pose refinement.}
\label{fig 3: Overview}
\vspace{-6pt}
\end{figure*}

\section{Methods}
\label{sec:methods}

As illustrated in Fig.~\ref{fig 3: Overview}, PRISM first extracts multi-resolution point representations, with a prompt-queried intra-patch aggregation to capture representative local geometry and rotation equivariance. Then, by constructing multi-scale correspondences and pose hypotheses,
it progressively refines the transformation through interpolation-driven alignment at increasingly higher resolutions to achieve precise registration.

\subsection{Pyramid Feature Extraction}
\label{sec3.1:feature extraction}

To extract features from multi-scale point cloud patches,
we employ a PAREConv-based Feature Pyramid Network~\cite{yao2024pare}
as the backbone.
Given a voxelized point cloud $\mathcal{P}^o$=$\{p_n^o\}_{n=1}^{|{\mathcal{P}}^o|}$ as input, it progressively down-samples the \textbf{original-resolution points} $\{p_n^o\}_{n=1}^{|{\mathcal{P}^o}|}$ to two pyramid levels and extracts the corresponding features at each scale.

The \textbf{fine-grained points} $\mathcal{P}^{f}$=$\{p_n^{f}\}_{n=1}^{|{\mathcal{P}^f}|}$ are downsampled
to the first pyramid resolution.
Their associated
features
include rotation-equivariant features $\hat{\mathbf{F}}^{\mathcal{P}^f}$$\in\mathbb{R}^{|{\mathcal{P}^f}| \times {d^f} \times 3}$, and rotation-invariant features $\tilde{\mathbf{F}}^{\mathcal{P}^f}$$\in \mathbb{R}^{|{\mathcal{P}^f}| \times 3{d^f}}$.
The \textbf{superpoints} $\mathcal{P}^{s}$=$\{p_n^{s}\}_{n=1}^{|{\mathcal{P}^s}|}$ are downsampled to the bottleneck resolution, each representing a point cloud patch.
Their corresponding rotation-invariant features are denoted as $\tilde{\mathbf{F}}^{\mathcal{P}^s}$.

Each fine-grained point is assigned to its nearest superpoint via a point-to-node grouping scheme~\cite{qin2022geometric}.
The fine-grained points grouped into the $i^{th}$ superpoint ${\mathbf{p}}_i^s$ collectively constitute its local patch $\mathcal{G}^{s}_i$.
The rotation-equivariant and rotation-invariant features of the fine-grained points within this patch are denoted by $\hat{\mathbf{F}}_{\mathcal{G}_i^s}^{\mathcal{P}^f}$ and $\tilde{\mathbf{F}}_{\mathcal{G}_i^s}^{\mathcal{P}^f}$.

\subsection{Prompt-Queried Aggregation (PQA)}
\label{sec3.2:prompt feature}

Considering point-to-node grouping relies solely on geometric proximity, superpoint patches inevitably contain outliers that may compromise their representations.
Therefore, it is crucial to aggregate salient features and points when constructing robust patch representations. To this end, we propose a Prompt-Queried Aggregation (PQA) module.

\begin{figure}[t!]
    \centering
    \includegraphics[trim={1.8cm 4.5cm 1.8cm 4.5cm},clip,page=1, width=\linewidth]{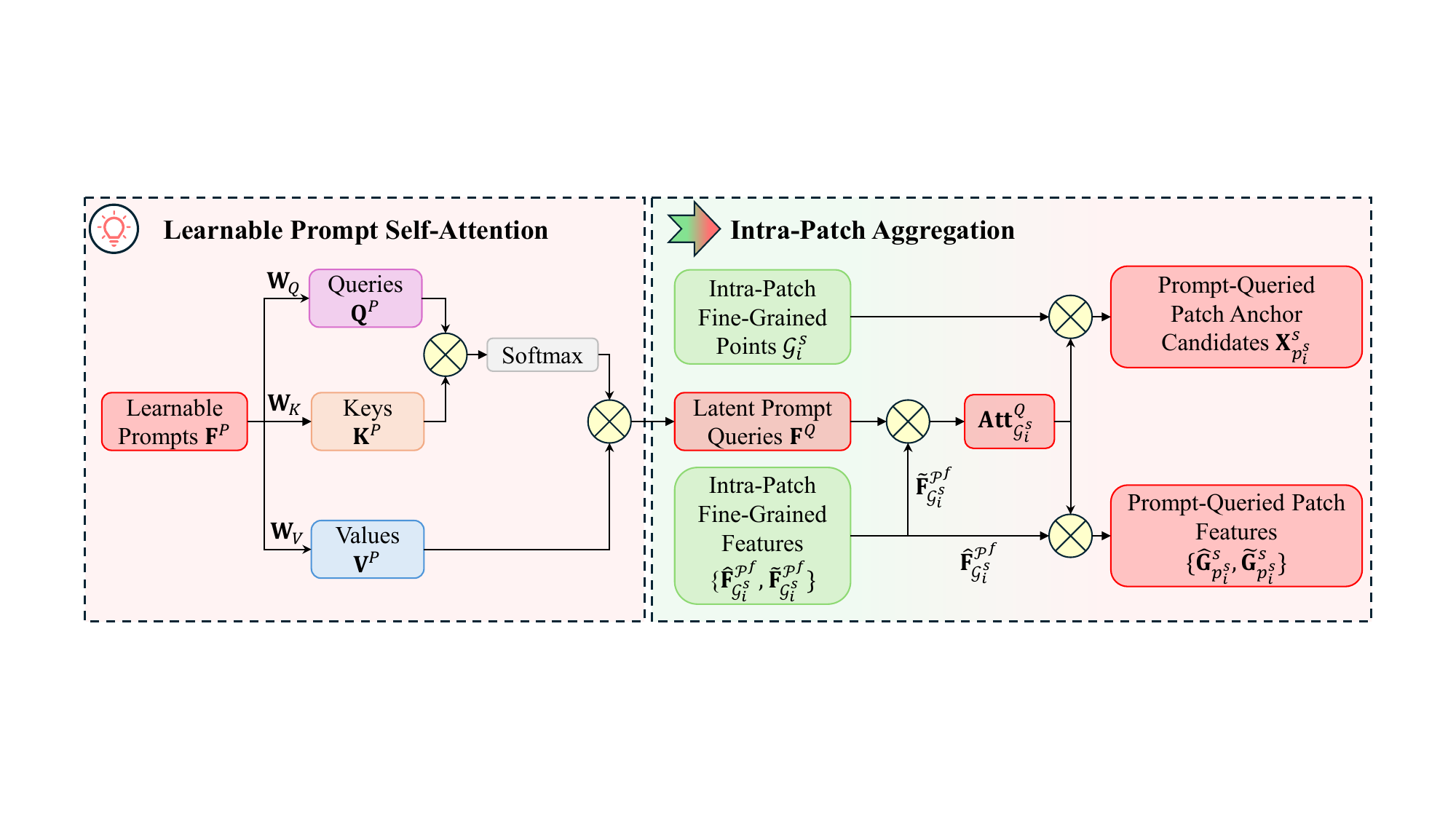}
    \caption{Illustration of the Prompt-Queried Aggregation (PQA) module that generates robust patch representations.}
    \label{fig 4: PQA illustration}
    \vspace{-4pt}
\end{figure}

As illustrated in Fig.~\ref{fig 4: PQA illustration}, a single-head self-attention layer transforms the learnable prompts
$\mathbf{F}^{P}\in\mathbb{R}^{K^P\times 3d^f}$
into $K^P$ latent queries $\mathbf{F}^{Q}$ of the same size.
For each superpoint patch $\mathcal{G}_i^s$, these queries attend to its fine-grained  rotation-invariant features
$\tilde{\mathbf{F}}_{\mathcal{G}_i^s}^{\mathcal{P}^f}$
to obtain prompt-to-point saliency scores $\mathbf{A}_i^Q$.
\begin{equation}
\label{eq3.2.4}
    \mathbf{A}^Q_{i}
    =
    \text{softmax} \left(
    \frac{1}{\sqrt{3d^f}} {\mathbf{F}^Q\,\left(\tilde{\mathbf{F}}^{\mathcal{P}^f}_{\mathcal{G}^{s}_i}\right)^\text{T}}
    \right)
\end{equation}
\begin{equation}
\label{eq3.2.5}
\scalebox{0.93}{$\displaystyle
\begin{aligned}
\hat{\mathbf{G}}_{p_i^s}^{s}
&= \mathbf{A}_{i}^{Q}
   \hat{\mathbf{F}}_{\mathcal{G}_i^s}^{\mathcal{P}^f},
\quad
\tilde{\mathbf{G}}_{p_i^s}^{s}
= \mathbf{A}_{i}^{Q}
  \tilde{\mathbf{F}}_{\mathcal{G}_i^s}^{\mathcal{P}^f},
\quad
\mathbf{X}_{p_i^s}^{s}
= \mathbf{A}_{i}^{Q}
  \mathcal{G}_i^s
\end{aligned}
$}
\end{equation}

Then,
$\mathbf{A}_i^Q\in\mathbb{R}^{K^P\times|\mathcal{G}_i^s|}$ is used to weight and aggregate the fine-grained rotation-equivariant features,
rotation-invariant features,
and point coordinates,
yielding $K^P$ prompt-queried patch \textbf{rotation-equivariant features} $\hat{\mathbf{G}}_{p_i^s}^{s}\in\mathbb{R}^{K^P\times d^f\times3}$, \textbf{rotation-invariant features} $\tilde{\mathbf{G}}_{p_i^s}^{s}\in\mathbb{R}^{K^P\times3d^f}$, and \textbf{patch anchor candidates} $\mathbf{X}_{p_i^s}^{s}\in\mathbb{R}^{K^P\times3}$.
Overall, PQA mitigates outlier-induced feature dilution and condenses salient intra-patch geometry into robust patch representations.

\subsection{Coarse-to-Fine Matching}
\label{sec3.3:matching}
Based on the point hierarchy, we establish coarse superpoint patch and fine-grained point correspondences.
At the superpoint level, we employ a Geometric Transformer~\cite{qin2022geometric} to jointly refine the rotation-invariant features $\tilde{\mathbf{F}}_X^{\mathcal{P}^s}$ and $\tilde{\mathbf{F}}_Y^{\mathcal{Q}^s}$ by iteratively exchanging global context across patches.
Then, a similarity matrix $\mathcal{M}^{s}$ is constructed, where the top-$k^s$ scoring entries are selected as superpoint patch correspondences $\hat{\mathcal{C}}^s$=$\{\langle p_i^s,q_i^s\rangle\}_{i=1}^{k^s}$.
For each patch correspondence $\langle\mathcal{G}^s_{p_i},\mathcal{G}^s_{q_i}\rangle$, a confidence matrix $\mathcal{M}^f_i$ is computed between their intra-patch points.
Only the top-1 scoring entry from each patch-pair confidence matrix is retained, yielding a limited number of $k^s$ fine-grained point correspondences $\hat{\mathcal{C}}^f$=$\{\langle p_i^f,q_i^f\rangle\}_{i=1}^{k^s}$.
With a more relaxed criterion,
a verification set $\mathcal{V}^f$ is constructed for hypothesis evaluation.

\subsection{Multi-Scale Hypothesis Proposer (MHP)}
\label{sec3.4:hypothesis proposer}
\begin{figure}[t]
    \centering
    \includegraphics[trim={8.5cm 2.0cm 11.4cm 2.0cm},clip,page=1, width=\linewidth]{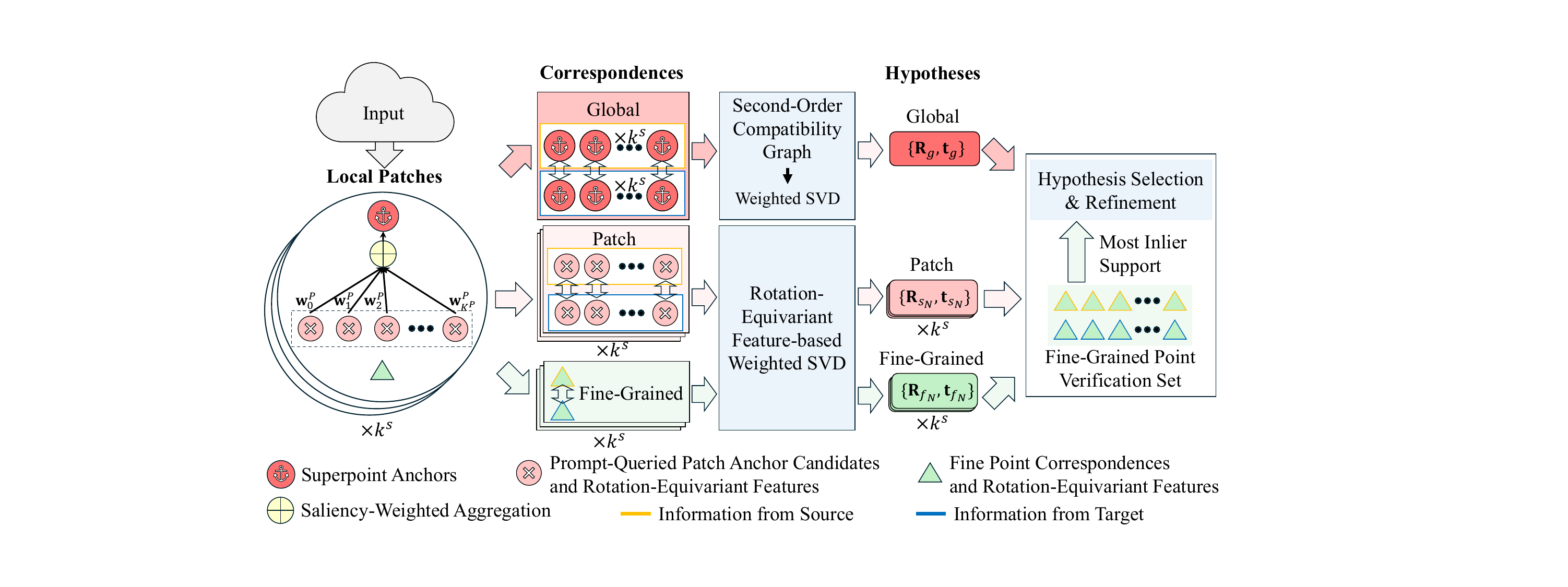}
    \caption{Illustration of the Multi-scale Hypothesis Proposer.}
    \label{fig 8: MHP illustration}
    \vspace{-4pt}
\end{figure}

With the constructed hierarchical correspondences, we generate pose hypotheses at three levels of granularity (\cref{fig 8: MHP illustration}).

\textbf{Global hypothesis.}
Although fixed-resolution voxelization and partial overlap introduce coordinate quantization and centroid offsets that limit direct pose estimation from superpoint correspondences, their global geometric consistency remains valuable for rejecting locally plausible yet globally inconsistent hypotheses.
To exploit this consistency, we construct a \textbf{superpoint anchor}
$\hat{\mathbf{X}}_{p_i^s}^{s}$ for each patch in a matched patch pair by saliency-weighted aggregation of its $K^P$ patch anchor candidates $\mathbf{X}_{p_i^s}^{s}$,
where the correspondence-specific prompt saliency $\mathbf{w}_i^P$ is computed from the similarities between their PQA rotation-invariant features
$\tilde{\mathbf{G}}_{p_i^s}^{s},\tilde{\mathbf{G}}_{q_i^s}^{s}$.
\begin{equation}
\mathbf{w}_i^P =
\operatorname{softmax}
\left(
\tilde{\mathbf{G}}_{p_i^s}^{s}
(\tilde{\mathbf{G}}_{q_i^s}^{s})^T
\right),\
\hat{\mathbf{X}}^s_{p^s_i} = \sum_{k=1}^{K^P} \mathbf{w}_{i,k}^{P} \odot \mathbf{X}_{{p^s_i},k}^s
\label{eq:3.4.1}
\end{equation}

In this way,
a set of superpoint anchor correspondences $\hat{\mathcal{X}}=\{\langle \hat{\mathbf{X}}^s_{p^s_i},  \hat{\mathbf{X}}^s_{q^s_i}\rangle\}_{i=1}^{k^s}$
can be derived based on
$\hat{\mathcal{C}}^s$.
We evaluate these correspondences using a second-order geometric compatibility matrix
$\mathcal{M}_{\mathrm{geo}}$~\cite{chen2022sc2pcr}
and apply local spectral decomposition~\cite{bai2021pointdsc}
to obtain inlier scores $\mathbf{e}\in\mathbb{R}^{k^s}$.
Finally, a global pose hypothesis $\mathbf{T}_{g}=\{\mathbf{R}_g, \mathbf{t}_g\}$ is obtained via weighted SVD.
\begin{equation}
\label{eq:3.4.2}
    \mathbf{R}_g, \mathbf{t}_g =
    \underset{\mathbf{R}\in\mathrm{SO}(3),\,\mathbf{t}\in\mathbb{R}^3}
    {\arg\min}
    \sum_{i}^{k^s} \mathbf{e}_i \left \| \mathbf{R} \hat{\mathbf{X}}^s_{p_s^i} + \mathbf{t} - \hat{\mathbf{X}}^s_{q_s^i} \right \|^2_2
\end{equation}

\textbf{Superpoint patch-wise hypothesis.}
As a complement to the global hypothesis, we propose a superpoint-wise pose hypothesis $\mathbf{T}_{s_i}$=$\left\{\mathbf{R}_{s_i}, \mathbf{t}_{s_i}\right\}$ for each correspondence $\langle p_i^s,q_i^s\rangle$, based on their prompt-queried rotation-equivariant features $\langle {\hat{\mathbf{G}}}^s_{p^s_i},  {\hat{\mathbf{G}}}^s_{q^s_i}\rangle$$\in\mathbb{R}^{K^P \times d^f \times 3}$
that can be interpreted as $K^P$$\times$$d^f$ pairs of virtual 3D observations
$\langle {\mathbf{g}}^{p^s_i},  {\mathbf{g}}^{q^s_i}\rangle$$\in\mathbb{R}^{3}$.
With patch-wise prompt saliency $\mathbf{w}_i^{P}$ from~\cref{eq:3.4.1}, the rotation $\mathbf{R}_{s_i}$ can be estimated via~\cref{eq3.4.3} and solved by SVD~\cite{kabsch1976svd}. The translation $\mathbf{t}_{s_i}$ can be solved by~\cref{eq:3.4.4} using patch anchor candidates $\langle\mathbf{X}_{p^s_i}^s, \mathbf{X}_{q^s_i}^s\rangle$$\in \mathbb{R}^{K^P \times 3}$. In the end, a set of $k^s$ superpoint hypotheses $\mathcal{T}_s$=$\{ \mathbf{T}_{s_i} \}_{i=1}^{k^s}$ can be proposed for all superpoint correspondences in $\hat{\mathcal{C}}^s$=$\{\langle p_i^s,q_i^s\rangle\}_{i=1}^{k^s}$.
\begin{gather}
\mathbf{R}_{s_i} =
\underset{\mathbf{R}\in\mathrm{SO}(3)}
    {\arg\min}
\sum_{k=1}^{K^P}
\mathbf{w}_{i,k}^P
\sum_{j=1}^{d^f}
\left\|
\mathbf{R}\mathbf{g}^{p_i^s}_{k,j}
-\mathbf{g}^{q_i^s}_{k,j}
\right\|_2^2
\label{eq3.4.3}\\
\mathbf{t}_{s_i} = \sum_{k=1}^{K^P}  \mathbf{w}_{i,k}^P \odot (\mathbf{X}_{q^s_i,k}^s - \mathbf{R}_{s_i} \mathbf{X}_{p^s_i,k}^s) \label{eq:3.4.4}
\end{gather}

\textbf{Fine-grained point-wise hypothesis.}
At a fine-grained granularity, same as in~\cite{yao2024pare}, we estimate a pose hypothesis $\mathbf{T}_{f_i}$=$\{\mathbf{R}_{f_i}, \mathbf{t}_{f_i}\}$
for each fine-grained point correspondence $\langle p_i^f, q_i^f \rangle$$\in$$\hat{\mathcal{C}}^f$.
The rotation $\mathbf{R}_{f_i}$ can be computed by applying SVD~\cite{kabsch1976svd} to their corresponding rotation-equivariant features $\hat{\mathbf{F}}{p_i^f}$ and $\hat{\mathbf{F}}{q_i^f}$, as in~\cref{eq3.4.5}.
The translation is subsequently obtained via~\cref{eq3.4.6}.
By performing this procedure over all correspondences in $\hat{\mathcal{C}}^f$=$\{\langle p_i^f,q_i^f\rangle\}_{i=1}^{k^s}$, a set of fine-grained point hypotheses $\mathcal{T}_f=\{\mathbf{T}_{f_i}\}^{k^s}_i$ can be proposed.
\begin{gather}
    \label{eq3.4.5}
    \mathbf{R}_{f_i} =
    \argmin_{\mathbf{R}\in\mathrm{SO}(3)}
    \left\|
    \hat{\mathbf{F}}_i^{\mathcal{P}^f}\mathbf{R}^T
    - \hat{\mathbf{F}}_i^{\mathcal{Q}^f}
    \right\|_F^2
    \\
    \label{eq3.4.6}
    \mathbf{t}_{f_i}=q_i^f-\mathbf{R}_{f_i}p_i^f
\end{gather}

\textbf{Hypothesis selection.}
Among the multi-scale hypotheses $\mathcal{T}$=$\{\mathbf{T}_g, \mathcal{T}_s, \mathcal{T}_f \}$,
the one with the highest inlier support in the verification set $\mathcal{V}^f$ is selected as the initial estimation $\hat{\mathbf{T}}^{(0)}$=$\{\mathbf{R}^{(0)}, \mathbf{t}^{(0)}\}$, as in~\cref{eq3.4.7}. $\llbracket \cdot \rrbracket$ is the Iverson bracket and $\tau_a^f$ is the acceptance radius.
The initial pose $\hat{\mathbf{T}}^{(0)}$ is then refined iteratively over $N_r$ iterations,
using the inlier correspondences that survive the previous iteration.
This obtains the iterative pose $\hat{\mathbf{T}}^{N_r}$
and surviving correspondence set $\mathcal{C}^{f}$.
\begin{equation}
\label{eq3.4.7}
\small
    \mathbf{R}^{(0)}, \mathbf{t}^{(0)}
    = \arg\max_{\mathbf{T}_i \in \mathcal{T}}
    \sum_{
    \mathcal{V}^f}
    \left \llbracket
        \left \|
            \mathbf{R}_i {\mathbf{p}}_{j}^f
            + \mathbf{t}_i
            - {\mathbf{q}}_{j}^f
         \right \|_2
        < \tau_a^f
    \right \rrbracket
\end{equation}

\subsection{Super-Resolution Refinement (SRR)}
\label{sec3.5:posture refinement}
The iterative pose $\hat{\mathbf{T}}^{N_r}$ is estimated from fine-grained point correspondences sampled at a fixed voxel resolution.
Due to voxel quantization, even inlier correspondences may not exactly satisfy the ground-truth transformation, introducing residual alignment errors that limit pose accuracy.
Although original-resolution points preserve finer geometric details, extracting and matching dense features for all of them is computationally expensive.
To reconcile geometric fidelity with efficiency, we propose Super-Resolution Refinement (SRR).

\textbf{Fine-grained point interpolation.}
We first apply feature-guided interpolation~\cite{Lu_2020_NeurIPS} to densify the fine-grained correspondence set $\mathcal{C}^f$.
Using the current pose estimate $\hat{\mathbf{T}}^{N_r}$, we transform all source fine-grained points $\mathcal{P}^f$ into the target frame to obtain $\tilde{\mathcal{P}}^f$.
For each transformed point $\tilde{p}_i^f$, we retrieve its $k^f$ nearest neighbors $\{q_{i,j}^f\}_{j=1}^{k^f}$ in $\mathcal{Q}^f$.
Their feature similarities determine the interpolation weights $\alpha_{i,j}$, where
the virtual corresponding point $\tilde{q}_i^{f}$ of $\tilde{p}_i^{f}$ is derived as a weighted sum of its $k^f$ neighbors.
\begin{equation}
\label{eq:3.5.1}
\small
    \alpha_{i,j} =
    \text{softmax}_j
    \big(
        \tilde{\mathbf{F}}_i^{\mathcal{P}^f}
        (\tilde{\mathbf{F}}_{i,j}^{\mathcal{Q}^f})^{T}
    \big),
    \quad
        \tilde{q}_i^{f}
    = \sum_{j=1}^{k^f} \alpha_{i,j} \, q_{i,j}^{f}
\end{equation}

The interpolated correspondences $\mathcal{C}^i$=$\{\langle \tilde{p}_i^{f}, \tilde{q}_i^{f} \rangle\}_{i=1}^{|\mathcal{P}^f|}$ are appended to $\mathcal{C}^f$, where
each correspondence is assigned an inlier weight
$w_l^d=\max(0,1-d_l/\tau_a^f)$ and $d_l=\|x_l-y_l\|_2$.
Then, a corrective transformation
$\Delta\mathbf{T}=(\Delta\mathbf{R},\Delta\mathbf{t})$
is estimated via weighted SVD by solving~\cref{eq:3.5.2}, and
the refined transformation is obtained as
$\hat{\mathbf{T}}^{\prime} =
    \Delta\mathbf{T} \, \hat{\mathbf{T}}^{N_r}$.
\begin{gather}
    \Delta\mathbf{R}, \Delta\mathbf{t} =
    \arg\min_{\mathbf{R}, \mathbf{t}}
    \sum_{i} \mathbf{w}_i^d
    \left \|
        \mathbf{R}\tilde{p}_i^{f} + \mathbf{t} - \tilde{q}_i^{f}
    \right \|^2_2  \label{eq:3.5.2}
\end{gather}

\textbf{Selective feature interpolation of original points.}
Extracting features for all original points $\mathcal{P}^o$ is computationally prohibitive.
We therefore exploit only geometrically plausible original points for efficiency and propose a coordinate-guided feature interpolation that transfers learned features
from fine-grained points to the selected set of original points.

Given the refined transformation
$\hat{\mathbf{T}}'$=$\{\hat{\mathbf{R}}',\hat{\mathbf{t}}'\}$,
candidate original-resolution correspondences are obtained by radius matching via~\cref{eq:3.5.3}.
It preserves only geometrically consistent points that are potentially task-relevant from the original point clouds, yielding refined subsets $\mathcal{P}^{r}$=$\{\, p_i^r \mid (p_i^r, q_j^r) \in \mathcal{C}^o \,\}$ and $\mathcal{Q}^{r}$=$\{\, q_j^r \mid (p_i^r, q_j^r) \in \mathcal{C}^o \,\}$
for feature interpolation.
\begin{gather}
    \label{eq:3.5.3}
    \mathcal{C}^o = \{({p}_i^o,{q}_j^o) | \|\hat{\mathbf{R}}^{\prime}{p}_i^o + \hat{\mathbf{t}}^{\prime} - {q}_j^o\|_2 < \tau_{match}\}
\end{gather}

For each refined point $p_i^r\in\mathcal{P}^r$, we retrieve its $k^{r2f}$ nearest neighbors
$\{p_{i,l}^f\}_{l=1}^{k^{r2f}}$
in the fine-grained point cloud $\mathcal{P}^f$.
The feature $\mathbf{F}_{i}^{\mathcal{P}^r}$ of $p_i^{r}$
is interpreted as a distance-weighted interpolation of its neighboring fine-grained features $\{\tilde{\mathbf{F}}_{i,l}^{\mathcal{P}^f}\}$ via \cref{eq:3.5.4},
where $\gamma$ is a temperature parameter.
$\mathbf{F}_{j}^{\mathcal{Q}^r}$ of
the refined point $q_j^{r} \in \mathcal{Q}^{r}$ can be obtained analogously.
This selective interpolation exploits original-resolution geometry while avoiding dense feature extraction over full point clouds.
\begin{equation}
\label{eq:3.5.4}
\small
\beta_{i,l} = \frac{\exp(-\gamma \|{p}_i^{r} - {p}_{i,l}^f\|_2)}{\sum_{l=1}^{k^{r2f}} \exp(-\gamma \|{p}_i^{r} - {p}_{i,l}^f\|_2)},\ \
\mathbf{F}_{i}^{\mathcal{P}^r} = \sum_{l=1}^{k^{r2f}} \beta_{i,l} \tilde{\mathbf{F}}_{i,l}^{\mathcal{P}^f}
\end{equation}

\textbf{Super-resolution alignment for pose refinement.}
Feature interpolation endows the refined original points $\mathcal{P}^{r}$ and $\mathcal{Q}^{r}$ with features $\mathbf{F}^{\mathcal{P}^r}$ and $\mathbf{F}^{\mathcal{Q}^r}$.
On top of it, we propose a feature-guided super-resolution that leverages both geometric proximity and feature similarity to generate a sub-voxel correspondence for refined original points $\mathcal{P}^{r}$.

For each point $p_i^r \in \mathcal{P}^{r}$, we first identify its $k^r$-nearest neighbors $\{q_{i,j}^{r}\}_{j=1}^{k^r}$ among the refined reference points $\mathcal{Q}^{r}$.
The neighbor-wise geometric proximity $\mathbf{w}_{i,j}^r$
is computed as \cref{eq:3.5.5}, where $\tau_r$ is the distance threshold.
The interpolation weight $\gamma_{i,j}$ is formulated as \cref{eq:3.5.7}, combining both feature similarity and geometric proximity.
The virtual corresponding point $\tilde{q}_i^{r}$ of ${p}_i^{r}$ is derived as a weighted interpolation over its $k^r$ neighbors via \cref{eq:3.5.7}.
For all $\mathcal{P}^{r}$, a set of sub-voxel correspondences $\mathcal{C}^r$=$\{\langle {p}_i^{r}, \tilde{q}_i^{r} \rangle\}_{i=1}^{|\mathcal{P}^r|}$ is mined and appended to the
correspondence sets $\{ \mathcal{C}^f, \mathcal{C}^i \}$ from previous steps, forming the super-resolution point correspondences $\mathcal{C}^m$=$\{ \mathcal{C}^f, \mathcal{C}^i, \mathcal{C}^r \}$ across multiple scales. Based on these unified correspondences, the final pose $\hat{\mathbf{T}}^{*}$ can be refined through a weighted rigid alignment procedure.

\begin{gather}
\mathbf{w}_{i,j}^r = \max\left(0, 1 - {\big\| \hat{\mathbf{R}}^{\prime} {p}^r_i + \hat{\mathbf{t}}^{\prime} - {q}^r_{i,j} \big\|_2} / {\tau_r}\right) \label{eq:3.5.5} \\
\gamma_{i,j} = \text{softmax}_j\left(\mathbf{F}_i^{\mathcal{P}^r} (\mathbf{F}_{i,j}^{\mathcal{Q}^r})^{T} \cdot \mathbf{w}_{i,j}^r \right),\quad
\tilde{q}_{i}^{r} = \sum_{j=1}^{k^r} \gamma_{i,j} q_{i,j}^{r} \label{eq:3.5.7}
\end{gather}

\subsection{Loss Functions}
\label{sec3.6:loss}
Following prior methods~\cite{qin2022geometric,yao2024pare}, we employ the overlap-aware circle loss $\mathcal{L}_{sm}$ for superpoint matching, and the fine-grained matching loss $\mathcal{L}_{fm}$ and rotation contrastive loss $\mathcal{L}_{fr}$~\cite{yao2024pare} to supervise rotation-invariant and rotation-equivariant point features.

To preserve rotation equivariance between positive patch pairs $\hat{\mathcal{C}}^s_{+}$, we introduce a \emph{Patch Rotation contrastive loss} $\mathcal{L}_{pr}$ to induce their prompt-queried rotation-equivariant features $\langle
\hat{\mathbf{G}}_{p_i^s}^{s},
\hat{\mathbf{G}}_{q_i^s}^{s}
\rangle$ to align with the ground-truth rotation $\mathbf{R}_{\mathrm{gt}}$.
In contrast, features of negative pairs $\hat{\mathcal{C}}^s_{-}$ without overlap are restricted to remain uncorrelated under arbitrary rotations.
\begin{equation}
\label{eq:3.6.2}
\footnotesize
    \begin{aligned}
    \mathcal{L}_{pr}
    &= \frac{1}{|\hat{\mathcal{C}}_+^s|}
    \sum_{(p_i^s,q_i^s)\in\hat{\mathcal{C}}_+^s}
    \Big[
    \big\|
    \hat{\mathbf{G}}_{p_i^s}^{s}\mathbf{R}_{\mathrm{gt}}^T
    - \hat{\mathbf{G}}_{q_i^s}^{s}
    \big\|_2 - \alpha
    \Big]_+ \\
    &+ \frac{1}{|\hat{\mathcal{C}}_-^s|}
    \sum_{(p_i^s,q_i^s)\in\hat{\mathcal{C}}_-^s}
    \Big[
    \beta -
    \big\|
    \hat{\mathbf{G}}_{p_i^s}^{s}\mathbf{R}_{\mathrm{gt}}^T
    - \hat{\mathbf{G}}_{q_i^s}^{s}
    \big\|_2
    \Big]_+
    \end{aligned}
\end{equation}

To enforce spatial equivariance between prompt-queried anchor candidates  $\{\langle \mathbf{X}_{p_i^s,k}^{s},
\mathbf{X}_{q_i^s,k}^{s}\rangle\}_{k=1}^{K^P}$  in each positive patch pair $\langle p_i^s, q_i^s \rangle$, we introduce a \emph{Patch Anchor equivariance loss} $\mathcal{L}_{pa}$.
It induces the corresponding anchor coordinates
to remain geometrically consistent under the ground-truth transformation $(\mathbf{R}_{\mathrm{gt}}, \mathbf{t}_{\mathrm{gt}})$.
As defined  in \cref{eq:3.6.3},
$\mathcal{L}_{pa}$ penalizes the misalignment between each transformed source anchor and its target counterpart, adaptively weighted by the patch-pair-specific prompt saliency $\mathbf{w}_{i,k}^P$ derived in~\cref{eq:3.4.1}.
\begin{equation}
\scalebox{0.9}{$\displaystyle
\mathcal{L}_{pa}
=
\frac{1}{k^s}
\sum_{(p_i^s,q_i^s)\in\hat{\mathcal{C}}_+^s}
\sum_{k=1}^{K^P}
w_{i,k}^P
\left[
\left\|
\mathbf{R}_{\mathrm{gt}}\mathbf{X}_{p_i^s,k}^s
+\mathbf{t}_{\mathrm{gt}}
-\mathbf{X}_{q_i^s,k}^s
\right\|_2
-\alpha
\right]_+
$}
\label{eq:3.6.3}
\end{equation}

During training, the above objectives are jointly optimized via an overall training loss $\mathcal{L}$ defined in \cref{eq:3.6.1}.
\begin{equation}
\label{eq:3.6.1}
\mathcal{L} =
\mathcal{L}_{sm} +
\mathcal{L}_{fm} +
\mathcal{L}_{fr} +
\mathcal{L}_{pr} +
\mathcal{L}_{pa}
\end{equation}

\setcounter{dbltopnumber}{1}
\begin{table*}[t]
  \centering
  \setlength{\tabcolsep}{1.8pt}
  \renewcommand{\arraystretch}{0.9}
  \resizebox{0.95\textwidth}{!}{\begin{tabular}{@{}l|*{8}{c}|*{8}{c}|c@{}}
    \toprule
    \multirow{3}{*}{\textbf{Method}}
    & \multicolumn{8}{c|}{\textbf{nuScenes}}
    & \multicolumn{8}{c|}{\textbf{nuScenes $\rightarrow$ LaRotNuScenes}}
    & \multirow{3}{*}{\shortstack{\textbf{Avg.}\\\textbf{Rank} $\downarrow$}} \\
    \cmidrule(lr){2-9}\cmidrule(lr){10-17}
    & \multicolumn{3}{c}{$(5^\circ,\,200\,\mathrm{cm})$}
    & \multicolumn{3}{c}{$(1^\circ,\,10\,\mathrm{cm})$}
    & \multirow{2}{*}{RRE* $\downarrow$}
    & \multirow{2}{*}{RTE* $\downarrow$}
    & \multicolumn{3}{c}{$(5^\circ,\,200\,\mathrm{cm})$}
    & \multicolumn{3}{c}{$(1^\circ,\,10\,\mathrm{cm})$}
    & \multirow{2}{*}{RRE* $\downarrow$}
    & \multirow{2}{*}{RTE* $\downarrow$}
    & \\
    \cmidrule(lr){2-4}\cmidrule(lr){5-7}\cmidrule(lr){10-12}\cmidrule(lr){13-15}
    & RRE $\downarrow$ & RTE $\downarrow$ & RR $\uparrow$
    & RRE $\downarrow$ & RTE $\downarrow$ & RR $\uparrow$
    & & &
    RRE $\downarrow$ & RTE $\downarrow$ & RR $\uparrow$
    & RRE $\downarrow$ & RTE $\downarrow$ & RR $\uparrow$
    & & & \\
    \midrule
    FCGF
    & 0.41 & 10.60 & 99.29 & 0.34 & 6.49 & 52.20 & 0.63 & 18.96
    & 0.58 & 13.86 & 52.30 & 0.37 & 6.48 & 21.76 & 77.77 & 853.24 & 8.12 \\
    Predator
    & 0.70 & 13.16 & 94.12 & 0.47 & 6.75 & 35.48 & 0.92 & 58.40
    & 0.79 & 14.86 & 97.84 & 0.49 & 6.79 & 28.92 & 2.35 & 27.17 & 9.06 \\
    CoFiNet
    & 0.56 & 11.96 & 96.39 & 0.41 & 6.73 & 42.35 & 0.86 & 39.50
    & 0.66 & 12.10 & \textbf{100.00} & 0.44 & 6.65 & 43.51 & 0.66 & 12.10 & 7.59 \\
    BUFFER
    & 0.32 & 6.92 & 97.10 & 0.29 & 5.36 & 84.28 & 0.38 & 31.46
    & 0.36 & 6.96 & \textbf{100.00} & 0.31 & 5.54 & \underline{85.41} & 0.36 & 6.96 & 4.97 \\
    GeoTrans
    & 0.21 & 6.49 & \textbf{100.00} & 0.19 & 4.97 & 85.34 & 0.21 & 6.49
    & 0.44 & 9.15 & 97.03 & 0.24 & 4.11 & 74.59 & 4.21 & 36.63 & 4.66 \\
    PARE
    & 0.40 & 8.32 & \underline{99.72} & 0.29 & 4.77 & 79.25 & 0.41 & 8.89
    & 0.53 & 13.69 & 64.05 & 0.28 & 4.76 & 46.22 & 59.94 & 367.72 & 6.56 \\
    UMEReg
    & 0.37 & 19.87 & 97.80 & \underline{0.17} & \underline{2.53} & 58.57 & 0.39 & 36.15
    & 0.71 & 22.79 & 79.32 & \underline{0.18} & \underline{2.32} & 51.35 & 30.76 & 147.13 & 6.38 \\
    DFAT
    & \underline{0.18} & \underline{5.77} & \textbf{100.00} & \underline{0.17} & 4.50 & \underline{89.80} & \underline{0.18} & \underline{5.77}
    & \underline{0.31} & \underline{6.87} & \underline{99.19} & 0.21 & 4.49 & 81.35 & 1.52 & 18.77 & \underline{2.97} \\
    UGP
    & 0.21 & 6.95 & \textbf{100.00} & 0.18 & 4.96 & 81.09 & 0.21 & 6.95
    & \underline{0.31} & 6.89 & \textbf{100.00} & 0.23 & 4.52 & 83.51 & \underline{0.31} & \underline{6.89} & 3.50 \\
    \addlinespace[1pt]
    PRISM~(Ours)
    & \textbf{0.13} & \textbf{2.95} & \textbf{100.00} & \textbf{0.12} & \textbf{2.26} & \textbf{95.61} & \textbf{0.13} & \textbf{2.95}
    & \textbf{0.19} & \textbf{3.10} & \textbf{100.00} & \textbf{0.13} & \textbf{2.14} & \textbf{94.05} & \textbf{0.19} & \textbf{3.10} & \textbf{1.19} \\
    \midrule
    \multicolumn{1}{c|}{}
    & \multicolumn{8}{c|}{\textbf{KITTI}}
    & \multicolumn{8}{c|}{\textbf{KITTI $\rightarrow$ LaRotKITTI}}
    & \multicolumn{1}{c}{} \\
    \midrule
    FCGF
    & 0.31 & 8.51 & 97.84 & 0.26 & 5.90 & 78.74 & 1.59 & 34.78
    & 0.76 & 20.12 & 42.94 & 0.34 & 7.21 & 14.47 & 63.09 & 630.34 & 8.19 \\
    Predator
    & 0.37 & 8.04 & \textbf{99.82} & 0.32 & 6.18 & 76.04 & 0.37 & 8.70
    & 1.20 & 47.24 & 42.34 & 0.35 & 6.65 & 11.72 & 29.57 & 540.18 & 8.06 \\
    CoFiNet
    & 0.38 & 8.65 & \underline{99.64} & 0.32 & 6.34 & 70.27 & 0.39 & 9.36
    & 0.69 & 27.16 & 92.34 & 0.30 & 6.72 & 37.32 & 1.75 & 47.90 & 7.53 \\
    BUFFER
    & 0.26 & 7.10 & \textbf{99.82} & 0.23 & 5.64 & 86.49 & 0.26 & 7.75
    & 0.37 & 21.18 & 93.66 & 0.17 & 5.86 & 70.45 & 0.67 & 31.48 & 4.94 \\
    GeoTrans
    & 0.23 & 6.24 & \textbf{99.82} & 0.19 & 5.06 & 90.27 & 0.23 & 6.90
    & 0.88 & 38.71 & 64.83 & 0.21 & 5.20 & 24.76 & 18.56 & 463.49 & 5.06 \\
    PARE
    & 0.24 & 5.41 & \textbf{99.82} & 0.20 & 4.09 & 93.51 & 0.24 & 6.07
    & 0.97 & 51.01 & 46.53 & 0.27 & 6.12 & 14.95 & 32.73 & 754.26 & 5.75 \\
    UMEReg
    & \underline{0.18} & 11.49 & \underline{99.64} & \underline{0.10} & \textbf{3.77} & 77.66 & \underline{0.19} & 13.74
    & \underline{0.30} & \underline{19.65} & \underline{93.90} & \textbf{0.04} & \textbf{1.83} & \underline{76.44} & \underline{0.60} & 29.64 & \underline{3.66} \\
    DFAT
    & 0.22 & \underline{5.27} & \textbf{99.82} & 0.17 & 4.26 & \underline{94.05} & 0.22 & \underline{5.93}
    & 1.43 & 51.45 & 37.56 & 0.35 & 5.18 & 11.12 & 44.48 & 1065.14 & 6.00 \\
    UGP
    & 0.24 & 7.14 & \textbf{99.82} & 0.21 & 5.30 & 82.34 & 0.25 & 7.79
    & 0.41 & 19.78 & \textbf{94.14} & 0.20 & 3.46 & 75.96 & 0.69 & \underline{29.22} & 4.41 \\
    \addlinespace[1pt]
    PRISM~(Ours)
    & \textbf{0.13} & \textbf{4.83} & \textbf{99.82} & \textbf{0.09} & \underline{3.89} & \textbf{94.95} & \textbf{0.13} & \textbf{5.48}
    & \textbf{0.27} & \textbf{18.13} & \textbf{94.14} & \underline{0.05} & \underline{2.01} & \textbf{80.38} & \textbf{0.57} & \textbf{27.61} & \textbf{1.41} \\
    \bottomrule
  \end{tabular}}
  \caption{Registration performance on nuScenes/LaRotNuScenes and KITTI/LaRotKITTI under conventional and stringent error thresholds. RRE\&RTE are computed over successfully registered pairs, whereas RRE*\&RTE* are computed over all test pairs.
}
  \label{tab:nuscenes_larotnuscenes_registration}
\vspace{-4pt}
\end{table*}

\section{Experiments}
\label{sec:experiments}

\subsection{Implementation Details}
All experiments are conducted in PyTorch on an RTX~4090 GPU.
We adopt the Adam optimizer with a batch size of~1, an initial learning rate of $1\times10^{-4}$, a weight decay of $1\times10^{-6}$, a learning-rate decay factor of $0.95$, and a decay step of 4. The training lasts for $60$ and $100$ epochs on KITTI and nuScenes.

\subsection{Benchmark Datasets and Evaluation Metrics}
We evaluate PRISM on two widely used  benchmarks for outdoor point cloud registration: KITTI Odometry~\cite{geiger2012kitti} and nuScenes~\cite{nuscenes2019}.
However, both benchmarks are dominated by pairs with relative rotations below $30^\circ$, leaving robustness to large rotations insufficiently assessed.
To address this bias, we construct LaRotKITTI and LaRotNuScenes, two dedicated test benchmarks comprising pairs with relative rotations spanning $30^\circ$ to $180^\circ$.
Models are trained under the standard KITTI and nuScenes protocols, with the LaRot benchmarks used solely to test large-rotation generalization.
We report Relative Rotation Error (RRE), Relative Translation Error (RTE), and Registration Recall (RR) under multiple error thresholds.

\subsection{Comparisons with  State-of-The-Arts}
\label{subsec:sotas}
We compare the proposed PRISM against SOTA PCR methods: FCGF~\cite{choy2019fcgf}, Predator~\cite{huang2021predator}, CoFiNet~\cite{yu2021cofinet}, GeoTransformer~\cite{qin2022geometric}, BUFFER~\cite{ao2023buffer}, PARE~\cite{yao2024pare}, UMEReg~\cite{haitman2024umeregrobust}, DFAT~\cite{fu2025DFAT}, and UGP~\cite{zeng2025ugp}.

As shown in~\cref{tab:nuscenes_larotnuscenes_registration}, under the conventional threshold,
despite the saturated recall, PRISM achieves the lowest RRE and RTE of $0.13^\circ$ and $2.95\,\mathrm{cm}$,
outperforming the runner-up DFAT by $27.8\%$ in RRE and $48.9\%$ in RTE.
Under the stringent threshold of $(1^\circ,10\mathrm{cm})$, the RR of all competing methods drops substantially, whereas PRISM retains a high RR of $95.61\%$ and surpasses the runner-up DFAT by 5.81\%.
The advantage of PRISM becomes more pronounced on LaRotNuScenes. Most competing methods suffer further RR degradation under severe rotational discrepancies, yet PRISM exhibits only a marginal decline in RR.
While BUFFER and UGP also exhibit robustness to large rotations, PRISM outperforms them in RR by $8.64\%$ and $10.54\%$, respectively.

Similar trends hold on KITTI and LaRotKITTI.
Under the conventional threshold,
PRISM achieves the highest RR and the lowest RRE/RTE.
Under the tightened threshold,
PRISM exhibits the smallest RR drop of $4.87\%$.
On LaRotKITTI, all methods suffer noticeable RR degradation, yet PRISM retains the highest RR of $80.38\%$, outperforming the runner-up UMEReg by $3.94\%$.
Although UMEReg obtains marginally lower RRE and RTE among successful registrations, PRISM attains the lowest all-pair RRE* and RTE*, demonstrating its greater overall registration reliability.

Overall, PRISM
consistently maintains high registration recall and low pose errors under large rotations and stringent thresholds, demonstrating
strong accuracy, robustness, and generalization ability in challenging outdoor scenarios.

\begin{figure*}[ht!]
    \centering
    \includegraphics[trim={1cm 3.7cm 0.5cm 3.0cm},clip,page=1, width=0.96\linewidth]{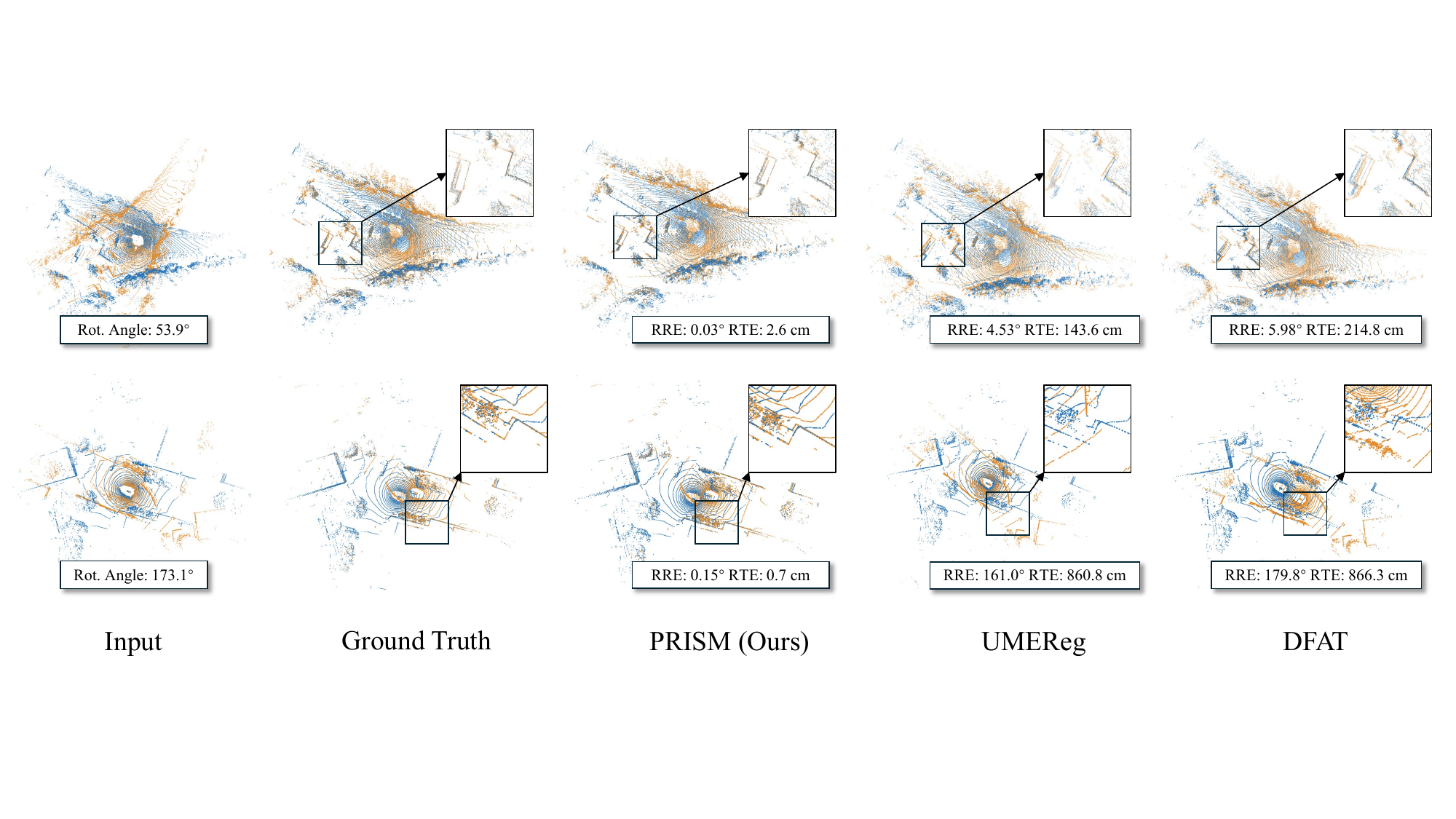}
    \caption{
    Challenging point cloud pairs from LaRotKITTI (top) and LaRotNuScenes (below).
    The enlarged regions illustrate that
    PRISM accurately aligns both global scene structure and fine-grained local geometry even under large relative rotations.
    }
    \label{fig 5: Qualitative results}
    \vspace{-6pt}
\end{figure*}

\subsection{Cross-Dataset Generalization}
\label{subsec:cross_dataset_generalization}

We further evaluate cross-dataset generalization by transferring models between KITTI and nuScenes without target-domain adaptation. \cref{tab:cross_dataset_generalization} summarizes the results.

\begin{table}[t]
  \centering
  \setlength{\tabcolsep}{6pt}
  \renewcommand{\arraystretch}{0.82}
  \resizebox{0.95\columnwidth}{!}{\begin{tabular}{@{}l@{\hspace{5pt}}*{6}{c}@{}}
    \toprule
    \multirow{2}{*}{\shortstack{\textbf{Method Trained}\\\textbf{on KITTI}}}
    & \multicolumn{3}{c}{\textbf{nuScenes}}
    & \multicolumn{3}{c}{\textbf{LaRotNuScenes}} \\
    \cmidrule(lr){2-4}\cmidrule(lr){5-7}
    & RRE $\downarrow$ & RTE $\downarrow$ & RR $\uparrow$
    & RRE $\downarrow$ & RTE $\downarrow$ & RR $\uparrow$ \\
    \midrule
    FCGF     & 0.38 & 6.31 & 38.17 & 0.52 & 6.48 & 2.57 \\
    Predator & 0.49 & 6.67 & 2.76  & 0.55 & 6.99 & 7.16 \\
    CoFiNet  & 0.40 & 6.65 & 16.57 & 0.44 & 7.01 & 20.00 \\
    BUFFER   & 0.31 & 5.61 & \underline{80.74} & 0.30 & 5.99 & \underline{74.19} \\
    GeoTrans & 0.28 & 6.02 & 18.84 & 0.30 & 5.60 & 43.92 \\
    PARE     & 0.37 & 5.86 & 14.66 & 0.44 & 6.22 & 17.97 \\
    UMEReg   & \underline{0.18} & \textbf{2.54} & 41.71 & \underline{0.18} & \textbf{2.28} & 47.30 \\
    DFAT     & 0.41 & 5.67 & 7.29 & 0.34 & 5.31 & 31.22 \\
    UGP      & 0.25 & 5.14 & 72.95 & 0.31 & 5.02 & 62.16 \\
    \addlinespace[1pt]
    PRISM~(Ours)
             & \textbf{0.12} & \underline{3.13} & \textbf{91.64}
             & \textbf{0.14} & \underline{2.60} & \textbf{91.89} \\
    \midrule
    \multirow{2}{*}{\shortstack{\textbf{Method Trained}\\\textbf{on nuScenes}}}
    & \multicolumn{3}{c}{\textbf{KITTI}}
    & \multicolumn{3}{c}{\textbf{LaRotKITTI}} \\
    \cmidrule(lr){2-4}\cmidrule(lr){5-7}
    & RRE $\downarrow$ & RTE $\downarrow$ & RR $\uparrow$
    & RRE $\downarrow$ & RTE $\downarrow$ & RR $\uparrow$ \\
    \midrule
    FCGF     & 0.34 & 6.73 & 49.01 & 0.35 & 6.98 & 11.96 \\
    Predator & 0.42 & 6.77 & 37.30 & 0.41 & 7.01 & 21.89 \\
    CoFiNet  & 0.35 & 6.50 & 39.10 & 0.36 & 6.53 & 43.30 \\
    BUFFER   & 0.24 & 5.58 & \underline{86.49} & \underline{0.17} & 5.72 & 71.89 \\
    GeoTrans & 0.26 & 5.78 & 48.29 & 0.22 & 3.75 & 72.61 \\
    PARE     & 0.23 & 4.93 & 52.61 & 0.22 & 5.27 & 47.01 \\
    UMEReg   & \underline{0.10} & \underline{3.70} & 70.45 & \textbf{0.04} & \textbf{1.66} & 67.11 \\
    DFAT     & 0.23 & 5.78 & 72.97 & 0.26 & 3.80 & \underline{76.79} \\
    UGP      & 0.24 & 5.57 & 79.28 & 0.28 & 4.29 & 73.44 \\
    \addlinespace[1pt]
    PRISM~(Ours)
             & \textbf{0.08} & \textbf{3.17} & \textbf{92.61}
             & \textbf{0.04} & \underline{1.81} & \textbf{77.27} \\
    \bottomrule
  \end{tabular}}
  \caption{
  Cross-dataset generalization under the stringent threshold $(1^\circ,\,10\,\mathrm{cm})$.
  Models are trained on one dataset and directly evaluated on the other without fine-tuning.
  }
  \label{tab:cross_dataset_generalization}
  \vspace{-4pt}
\end{table}

PRISM achieves the lowest RRE and highest RR across all four cross-dataset transfer settings, demonstrating consistently accurate and reliable cross-domain generalization.
Its advantage is particularly pronounced in the KITTI-to-nuScenes/LaRotNuScenes transfers, where it surpasses the strongest competing method BUFFER in RR by $10.9\%$ and $17.7\%$, respectively.
Although UMEReg attains the lowest RTE in three settings, which are computed over fewer successful registrations,
PRISM registers a broader set of test pairs while maintaining the lowest RRE and competitive RTE.
These results demonstrate that PRISM achieves a stronger balance between pose accuracy and registration reliability, while generalizing robustly across joint domain shifts and severe rotational discrepancies.

\subsection{Ablation Study}
We conduct ablation studies to evaluate the contributions of the three core components of PRISM: PQA, MHP, and SRR.

As shown in~\cref{tab:ablation_study}, the point-level hypothesis (MHP-P) establishes a reasonable baseline but remains vulnerable to rotation-induced mismatches.
Jointly introducing PQA and the patch-level hypothesis (MHP-S) substantially improves registration robustness, increasing RR by $16.89\%$ on LaRotNuScenes and $4.31\%$ on LaRotKITTI.
This demonstrates that prompt-queried patch representations effectively capture salient patch geometry while preserving rotation equivariance under large rotations.
Adding the global hypothesis (MHP-G) further improves RR by $4.05\%$ and $9.45\%$ on LaRotNuScenes and LaRotKITTI.
This confirms the importance of enforcing global structural consistency when local correspondences become unreliable under severe rotational discrepancies.
Notably, MHP-S and MHP-G contribute most on LaRotNuScenes and LaRotKITTI, respectively, highlighting their complementary roles in exploiting local patch geometry and global structural consistency for robust large-rotation registration.
Finally, SRR primarily improves pose precision, reducing RRE by $35.0\%$ and $70.6\%$ and RTE by $48.3\%$ and $50.2\%$ on LaRotNuScenes and LaRotKITTI, respectively, while further improving RR.
Consequently, the complete model achieves the best results across all metrics.
Overall, PQA and MHP substantially enhance hypothesis robustness under large rotations, whereas SRR recovers sub-voxel geometric fidelity for accurate pose refinement.

\subsection{Visualization
Results}

\cref{fig 5: Qualitative results} presents two challenging examples from LaRotKITTI and LaRotNuScenes, comparing PRISM with UMEReg and DFAT, the respective runners-up in terms of average rank on the two datasets in~\cref{tab:nuscenes_larotnuscenes_registration}.
The first example shows that PRISM accurately aligns both global scene structure and fine-grained local geometry, whereas the competing methods exhibit noticeable residual rotational and translational misalignments.
In the second case, PRISM successfully recovers the alignment at an extreme relative rotation of $173.1^\circ$, while UMEReg and DFAT fail.
These qualitative results demonstrate the robustness and high-fidelity registration capability of PRISM under severe rotational discrepancies.

\begin{table}[t]
\centering
\setlength{\tabcolsep}{3pt}
\renewcommand{\arraystretch}{1.0}
\resizebox{\columnwidth}{!}{\begin{tabular}{l|ccccc|ccc|ccc}
\toprule

& \multirow{2}{*}{PQA}
& \multicolumn{3}{c}{MHP}
& \multirow{2}{*}{SRR}
& \multicolumn{3}{c|}{\textbf{LaRotNuScenes}}
& \multicolumn{3}{c}{\textbf{LaRotKITTI}} \\

\cmidrule(lr){3-5}
\cmidrule(lr){7-9}
\cmidrule(lr){10-12}

&
& -P & -S & -G &
& RRE $\downarrow$ & RTE $\downarrow$ & RR $\uparrow$
& RRE $\downarrow$ & RTE $\downarrow$ & RR $\uparrow$ \\

\midrule

1) &  & \checkmark &  &  &
   & 0.25 & 4.52 & 71.76
   & 0.19 & 4.19 & 65.07 \\

2) & \checkmark & \checkmark & \checkmark &  &
   & 0.22 & 4.19 & 88.65
   & 0.18 & 4.08 & 69.38 \\

3) & \checkmark & \checkmark & \checkmark & \checkmark &
   & 0.20 & 4.14 & 92.70
   & 0.17 & 4.04 & 78.83 \\

4) & \checkmark & \checkmark & \checkmark & \checkmark & \checkmark
   & \textbf{0.13} & \textbf{2.14} & \textbf{94.05}
   & \textbf{0.05} & \textbf{2.01} & \textbf{80.38} \\

\bottomrule
\end{tabular}}
\caption{Ablation study on the
Prompt-Queried Aggregation (PQA), Multi-Scale Hypothesis Proposer (MHP), and Super-Resolution Refinement (SRR).
`-P', `-S', and `-G' denote the point-wise, patch-wise, and global hypotheses in MHP.}
\label{tab:ablation_study}
\vspace{-4pt}
\end{table}

\section{Conclusions}
\label{sec:conclusions}

In this work, we propose PRISM for robust outdoor point cloud registration under large rotations.
It selectively captures salient intra-patch geometry through prompt-queried rotation-equivariant representations;
generates complementary pose hypotheses from global, patch, and point-level evidence;
and recovers sub-voxel correspondences for high-fidelity pose refinement.
We further introduce LaRotKITTI and LaRotNuScenes
for evaluating large-rotation generalization.
Experiments demonstrate that PRISM maintains high registration recall and low pose errors under severe rotations, stringent evaluation thresholds, and domain shifts.

\bibliographystyle{aaai2027}
\bibliography{aaai2027}

\appendix
\twocolumn[
  \vbox to \titlebox{
    \hsize\textwidth
    \centering
    \vskip 0.625in minus 0.125in
    {\LARGE\bfseries PRISM: Prompt-Queried Rotation-Equivariant Representations for Outdoor Point Cloud Registration under Large Rotations\par}
    \vskip 0.1in plus 0.5fil minus 0.05in
    {\Large\bfseries Supplementary Material\par}
    \vskip .2em plus 0.25fil
    \vskip 1em plus 2fil
  }
]
\setcounter{figure}{0}
\setcounter{table}{0}
\setcounter{equation}{0}
\renewcommand{\theHfigure}{supp.\arabic{figure}}
\renewcommand{\theHtable}{supp.\arabic{table}}
\renewcommand{\theHequation}{supp.\arabic{equation}}
\renewcommand{\thefigure}{S\arabic{figure}}
\renewcommand{\thetable}{S\arabic{table}}
\renewcommand{\theequation}{S\arabic{equation}}
\defcitealias{choy2019fcgf}{Choy et al.}
\defcitealias{haitman2024umeregrobust}{Haitman et al.}

In this supplementary material, we provide some additional details regarding the proposed method.

\section{Preliminaries: Rotation Equivariance}\label{Preliminaries}
Rotation equivariance~\cite{deng2021vector} is a cornerstone of our module design.
It refers to the property that feature embeddings respond in alignment with 3D rotations.
This section summarizes the fundamental principles of rotation equivariance and explains how the PAREConv-FPN backbone and our Prompt-Queried Aggregation (PQA) module leverage these properties for pose estimation.

\subsection{Definition of Rotation Equivariance}
Formally,
as defined in~\cref{sup.RE.rep},
a mapping $f$ is rotation-equivariant if
rotating the input $\mathbf{X}\in\mathbb{R}^{C\times 3}$ results in an equivalent rotation of its feature representations $f(\mathbf{X})$.
\begin{equation}
    f(\mathbf{X}\mathbf{R}) = f(\mathbf{X})\mathbf{R}, \qquad
    \forall\, \mathbf{R}\in SO(3)
\label{sup.RE.rep}
\end{equation}

This characteristic ensures that the feature representations
$ f(\mathbf{X}\mathbf{R})$ and $f(\mathbf{X})$
preserve exactly the same rotational relationship as their corresponding inputs
$\mathbf{X}\mathbf{R}$ and $\mathbf{X}$.
In other words, an equivariant mapping faithfully carries the geometric transformation from the input space into the feature space.
Such a property is inherently desirable for point cloud registration, where an unknown rigid transformation between the source and target point clouds can be preserved in the latent space and recovered from the learned features.

\subsection{Rotation-Equivariant Operations}
An arbitrary rotation $\mathbf{R}$ applied to a vector-list representation $\mathbf{F}\in\mathbb{R}^{C\times 3}$ can be retained under several commonly used operations. The proof is as follows.

\noindent\textbf{Linear Operation.}
Given a vector-list representation $\mathbf{F}\!\in\!\mathbb{R}^{C\times 3}$ and a
learnable matrix $\mathbf{W}\!\in\!\mathbb{R}^{C'\times C}$,
applying $\mathbf{W}$ to $\mathbf{F}$ corresponds to a channel mixing operation.
The rotation $\mathbf{R}$ only acts on the last dimension of $\mathbf{F}$.
Therefore,
their order is interchangeable.
As in~\cref{sup.RE.LinearOperation}, left multiplication $\mathbf{W}$ naturally commutes with the rotation action $\mathbf{R}$, proving
the linear mapping operation is rotation-equivariant.
\begin{equation}
    \mathbf{W}(\mathbf{F}\mathbf{R})
   = (\mathbf{W}\mathbf{F})\mathbf{R}
\label{sup.RE.LinearOperation}
\end{equation}

\noindent\textbf{Linear Combination.}
Let $f_1$ and $f_2$ be two rotation-equivariant mappings applied to $\mathbf{F}$.
A linear combination of them remains rotation-equivariant, as the rotation action distributes over vector addition and scalar multiplication.
\cref{sup.RE.LinearCombination}
proves that a linear combination of rotation-equivariant
mappings remains rotation-equivariant.
\begin{equation}
    \begin{aligned}
(\lambda_1 f_1 + \lambda_2 f_2)(\mathbf{F}\mathbf{R})
&= \lambda_1 f_1(\mathbf{F}\mathbf{R})
 + \lambda_2 f_2(\mathbf{F}\mathbf{R}) \\
&=\lambda_1 f_1(\mathbf{F})\mathbf{R}
+ \lambda_2 f_2(\mathbf{F})\mathbf{R}\\
&=
(\lambda_1 f_1(\mathbf{F})
+ \lambda_2 f_2(\mathbf{F}))\mathbf{R}\\
&=
((\lambda_1 f_1
+ \lambda_2 f_2)(\mathbf{F}))\mathbf{R}
\end{aligned}
\label{sup.RE.LinearCombination}
\end{equation}

\subsection{Rotation Equivariance of the Backbone}

A PAREConv~\cite{yao2024pare} layer is formulated as in~\cref{sup.RE.PAREConv}. $p_i$ denotes the query point,
$p_j \in \mathcal{N}_i$ represents the neighboring points of $p_i$,
and $\gamma_{jk}$ is the correlation score between $p_j$ and the $k^\text{th}$
shadow kernel point. $\mathbf{W}_k$ and $\mathbf{F}_j$ denote the learnable weight
matrix associated with the $k^\text{th}$ kernel point and the rotation-equivariant feature of $p_j$, respectively.
In~\cref{sup.RE.PAREConv}, a PAREConv layer
applies linear projections to the input vector-list features and combines the results through weighted linear combination.
According to~\cref{sup.RE.LinearOperation} and~\cref{sup.RE.LinearCombination},
these operations are both rotation-equivariant, so
the PAREConv layer is rotation-equivariant.

\begin{equation}
\mathrm{PAREConv}(p_i)
=
\sum_{p_j \in \mathcal{N}_i} \sum_{k} \gamma_{jk}\, \mathbf{W}_k \mathbf{F}_j
\label{sup.RE.PAREConv}
\end{equation}

\subsection{Rotation Equivariance of the PQA module}
As described in \cref{sec3.2:prompt feature} of the main text,
the PQA module forms patch-level rotation-equivariant features $\hat{\mathbf{G}}^s_{p_i^s}$ by aggregating the point-level rotation-equivariant features $\hat{\mathbf{F}}^{\mathcal{P}^f}_{\mathcal{G}^{s}_i}$ within each patch $\mathcal{G}_i^s$
through~\cref{sup.RE.PQA}.
\begin{equation}
\hat{\mathbf{G}}^s_{p_i^s}
    = \mathbf{A}^Q_{\mathcal{G}^{s}_i}\,
      \hat{\mathbf{F}}^{\mathcal{P}^f}_{\mathcal{G}^{s}_i}
\label{sup.RE.PQA}
\end{equation}

As shown in~\cref{sup.RE.PQA}, $\hat{\mathbf{G}}^s_{p_i^s}$ is obtained by applying the rotation-invariant attention weights $\mathbf{A}^Q_{\mathcal{G}^{s}_i}$ to $\hat{\mathbf{F}}^{\mathcal{P}^f}_{\mathcal{G}^{s}_i}$,
which is exactly a linear mapping operation that proves rotation-equivariant by~\cref{sup.RE.LinearOperation}.
Therefore, the Prompt-Queried Aggregation (PQA) is also a rotation-equivariant operation,
yielding the PQA representations $\hat{\mathbf{G}}^s_{p_i^s}$
that are equivariant to rotations.
This reveals the inherent rationale behind our PQA module to utilize the rotation-equivariance property of $\hat{\mathbf{G}}^s_{p_i^s}$ for generating patch-level pose hypotheses.

\section{Additional Details on the Methodology}
\subsection{Backbone Network}
We adopt the hierarchical PAREConv-FPN~\cite{yao2024pare} as the backbone to extract multi-scale rotation-equivariant and invariant features.
The network processes the input point cloud through three convolutional stages, where the point cloud is progressively downsampled to form a sparse hierarchy.
Each stage contains three PARE-ResBlocks, with the first block performing strided convolution on the newly downsampled points.
After feature extraction on the sparse hierarchy, two nearest-neighbor upsampling layers decode the features back to denser resolutions. Skip connections are introduced by concatenating encoder features with corresponding decoder features, followed by a VN-Block~\cite{deng2021vector} for feature fusion. Finally, two
VN-Invariant layers~\cite{deng2021vector} generate rotation-invariant features for superpoints and fine-grained points.

\subsection{Fine-Grained Point Matching}
Following prior work~\cite{lindenberger2023lightglue, yao2024pare}, we compute point matches within each patch correspondence $\langle\mathcal{G}^s_{p_i},\mathcal{G}^s_{q_i}\rangle$ by integrating both matchability and saliency scores.
Each point feature is first projected into a shared embedding space, where pairwise similarities are computed to form the raw matchability matrix $\mathbf{M}_{\mathcal{G}^s_{p_i},\mathcal{G}^s_{q_i}}$.
In parallel, a saliency head predicts point-wise saliency scores $\sigma_{\mathcal{G}^s_{p_i}}\in\mathbf{R}^{|\mathcal{G}^s_{p_i}|}$ and $\sigma_{\mathcal{G}^s_{q_i}}\in\mathbf{R}^{|\mathcal{G}^s_{q_i}|}$ for all points in the source and target patches, ensuring that less informative points contribute less to matching.

The matchability matrix is then normalized with a dual-softmax operation and fused with the saliency scores, constructing a confidence matrix $\mathcal{M}^f_i$ in~\cref{sup.Network.FineMatching}. $\phi(\cdot)$ denotes the softmax operator.
This matrix represents the likelihood of each source point matching each target point.
\begin{equation}
    \mathcal{M}^f_i=\sigma_{\mathcal{G}^s_{p_i}}\sigma_{\mathcal{G}^s_{q_i}}\phi(\mathbf{M}_{\mathcal{G}^s_{p_i},\mathcal{G}^s_{q_i}})_{\mathcal{G}^s_{p_i}}\phi(\mathbf{M}_{\mathcal{G}^s_{p_i},\mathcal{G}^s_{q_i}})_{\mathcal{G}^s_{q_i}}
    \label{sup.Network.FineMatching}
\end{equation}

As stated in \cref{sec3.3:matching} of the main text, only the top-1 scoring entry from each patch-pair confidence matrix  $\mathcal{M}^f_i$
is retained, yielding a limited number of $k^s$ fine-grained point correspondences $\hat{\mathcal{C}}^f$=$\{\langle p_i^f,q_i^f\rangle\}_{i=1}^{k^s}$.
Concurrently,
fine-grained point pairs whose confidence score ranks within the top-2 of either row or column in each confidence matrix are aggregated
to form
a verification set $\mathcal{V}^f$ for hypothesis evaluation.

\section{Additional Implementation Details}

The parameter settings of the backbone network follow prior work~\cite{qin2022geometric,yao2024pare}.
The initial voxel size, feature dimension, and downsample ratio are set to $0.3\,\mathrm{m}$, 63, and 2.5, respectively, for both KITTI and nuScenes.

In the Prompt-Queried Aggregation (PQA) module, the number of learnable prompts is set to $K^P$=$8$, which yields the best performance among ${2,4,8,16}$.
The patch anchor candidates
$\mathbf{X}^s_{p_i^s}$ and their associated rotation-equivariant features $\hat{\mathbf{G}}^s_{p_i^s}$ have shapes $\mathbb{R}^{8\times 3}$ and
$\mathbb{R}^{8\times D_s\times 3}$, respectively, where the feature dimension $D_s$ is set to 21.

During coarse-to-fine matching, we construct $k^s$=$256$ patch correspondences and extract the same number of fine-grained point correspondences, each producing a pose hypothesis at the patch or point level.
Plus a global hypothesis generated from $256$ pairs of correlated superpoint anchors, the Multi-Scale Hypothesis Proposer (MHP) brings a total number of $513$ pose hypotheses.
During hypothesis selection, the verification-set acceptance radius $\tau_a^f$ is set to $0.6\,\mathrm{m}$ for both KITTI and nuScenes.

In the Super-Resolution Refinement (SRR) module, the fine-grained point interpolation leverages $k^f$=$6$ neighbors in an acceptance radius of $0.6\,\mathrm{m}$ for both KITTI and nuScenes. In the selective feature interpolation and super-resolution stage, we take $k^{r2f}$=$8$ neighbors for feature interpolation and $k^r$=$6$ neighbors for sub-voxel point interpolation, with an acceptance radius threshold $\tau_r$ of $0.3\,\mathrm{m}$ for both benchmarks.

\section{Evaluation Metrics}
Following standard practice in point cloud registration~\cite{qin2022geometric, yao2024pare},
we evaluate our approach using multiple metrics.
These metrics include Relative Rotation Error (RRE), Relative Translation Error (RTE), Registration Recall (RR), and Inlier Ratio (IR),
which comprehensively assess the accuracy of pose estimation, registration success rate, and correspondence quality.

\noindent\textbf{Relative Rotation Error (RRE).}
Given an estimated rotation matrix $\mathbf{R}_{est} \in SO(3)$ and the ground-truth rotation $\mathbf{R}_{gt} \in SO(3)$,
the relative rotation error (RRE) measures the angular discrepancy between $\mathbf{R}_{est}$ and $\mathbf{R}_{gt}$ on the rotation manifold,
formulated
as~\cref{sup.EM.RRE}.
\begin{equation}
    \mathrm{RRE} =
    \arccos\!\left(
    \frac{\operatorname{trace}\!\big(\mathbf{R}_{est}^T \mathbf{R}_{gt}\big) - 1}{2}
    \right)
    \label{sup.EM.RRE}
\end{equation}

\noindent\textbf{Relative Translation Error (RTE).}
Let $\mathbf{t}_{est}$ and $\mathbf{t}_{gt}$ denote the estimated and ground-truth translation vectors, respectively.
The relative translation error (RTE) is defined as the Euclidean distance between $\mathbf{t}_{est}$ and $\mathbf{t}_{gt}$ in~\cref{sup.EM.RTE}.
Following prior work, we report RTE in centimeters.
\begin{equation}
    \mathrm{RTE} = \big\lVert \mathbf{t}_{est} - \mathbf{t}_{gt} \big\rVert_2
    \label{sup.EM.RTE}
\end{equation}
\noindent\textbf{Registration Recall (RR).}
Registration recall (RR)
evaluates the fraction of test point cloud pairs for which the predicted pose achieves satisfactory alignment accuracy.
A registration is deemed successful if the relative rotation error (RRE) is below the angular threshold~$\tau_\theta$ and the relative translation error (RTE) is below the distance threshold~$\tau_d$.
The metric is formulated in~\cref{sup.EM.RR}, where $\llbracket\cdot\rrbracket$ denotes the Iverson bracket.
\begin{equation}
    \mathrm{RR} = \frac{1}{M}\sum_{i=1}^M\left\llbracket \mathrm{RRE}\leq \tau_\theta \wedge \mathrm{RTE} \leq \tau_d \right\rrbracket
\label{sup.EM.RR}
\end{equation}

\noindent\textbf{Inlier Ratio (IR).} The inlier ratio (IR) quantifies the proportion of the estimated correspondences $\mathcal{C}_{est}$ that are geometrically consistent with the ground-truth transformation $\{ \mathbf{R}_{gt},  \mathbf{t}_{gt}\}$.
As formulated in~\cref{sup.EM.IR}, a correspondence $\langle {p}_i, q_i\rangle$ is regarded as an inlier if its residual distance under the ground-truth transformation is below the inlier threshold $\tau_{ir}$, where $\tau_{ir}$ is set to $0.6\,\text{m}$ for both KITTI and nuScenes.
Higher inlier ratio (IR) indicates more reliable correspondence mining and stronger robustness to outliers.
\begin{equation}
    \mathrm{IR} = \frac{1}{\left|\mathcal{C}_{est}\right|}\sum_{(p_i,q_j)\in\mathcal{C}_{est}} \left\llbracket \big\lVert \mathbf{R}_{gt} p_i + \mathbf{t}_{gt} - q_j \big\lVert < \tau_{ir} \right\rrbracket
\label{sup.EM.IR}
\end{equation}

\section{More Experimental Results}
To validate the proposed PRISM, we conduct more comprehensive experiments and analyses below.

\begin{table*}[t]
  \centering
  \setlength{\tabcolsep}{2.5pt}
  \renewcommand{\arraystretch}{0.94}
  \resizebox{\textwidth}{!}{\begin{tabular}{@{}l|*{5}{c}|*{5}{c}|*{5}{c}|c@{}}
    \toprule
    \multirow{2}{*}{\textbf{Method}}
    & \multicolumn{5}{c|}{\textbf{Small $\boldsymbol{[0^\circ,30^\circ]}$}}
    & \multicolumn{5}{c|}{\textbf{Large $\boldsymbol{(30^\circ,90^\circ]}$}}
    & \multicolumn{5}{c|}{\textbf{Extreme $\boldsymbol{(90^\circ,180^\circ]}$}}
    & \multirow{2}{*}{\shortstack{\textbf{Avg.}\\\textbf{Rank} $\downarrow$}} \\
    \cmidrule(lr){2-6}\cmidrule(lr){7-11}\cmidrule(lr){12-16}
    & RRE $\downarrow$ & RTE $\downarrow$ & RRE* $\downarrow$ & RTE* $\downarrow$ & RR $\uparrow$
    & RRE $\downarrow$ & RTE $\downarrow$ & RRE* $\downarrow$ & RTE* $\downarrow$ & RR $\uparrow$
    & RRE $\downarrow$ & RTE $\downarrow$ & RRE* $\downarrow$ & RTE* $\downarrow$ & RR $\uparrow$ & \\
    \midrule
    \multicolumn{17}{c}{\textbf{nuScenes \& LaRotNuScenes}} \\
    \midrule
    FCGF
    & 0.34 & 6.49 & 0.43 & 15.02 & 52.51
    & 0.36 & 6.50 & 6.79 & 150.40 & 37.05
    & -- & -- & 176.74 & 1838.27 & 0.00 & 8.87 \\
    Predator
    & 0.47 & 6.74 & 0.92 & 58.87 & 35.94
    & 0.51 & 7.07 & 1.26 & 24.59 & 25.22
    & 0.47 & 6.57 & 3.85 & 30.63 & 32.58 & 8.80 \\
    CoFiNet
    & 0.41 & 6.74 & 0.86 & 39.82 & 42.68
    & 0.44 & 6.58 & 0.61 & 11.24 & 45.76
    & 0.44 & 6.70 & 0.75 & 13.48 & 38.71 & 7.70 \\
    BUFFER
    & 0.29 & 5.37 & 0.39 & 31.78 & 84.29
    & 0.30 & 5.59 & 0.35 & 6.79 & 85.49
    & 0.31 & 5.41 & \underline{0.37} & \underline{7.18} & \underline{85.16} & 4.90 \\
    GeoTrans
    & 0.19 & 4.98 & 0.21 & 6.49 & 85.37
    & 0.23 & 3.56 & 0.57 & 6.94 & 91.07
    & 0.26 & 5.60 & 9.25 & 77.77 & 51.29 & 4.83 \\
    PARE
    & 0.29 & 4.76 & 0.41 & 8.83 & 79.56
    & 0.29 & 4.78 & 0.44 & 10.76 & 78.12
    & 0.47 & 5.60 & 142.48 & 863.03 & 0.65 & 6.57 \\
    UMEReg
    & \underline{0.17} & \underline{2.55} & 0.39 & 36.48 & 58.18
    & \underline{0.19} & \underline{2.40} & 0.72 & 18.92 & 70.76
    & \underline{0.15} & \textbf{1.85} & 72.41 & 324.44 & 25.48 & 5.30 \\
    DFAT
    & \underline{0.17} & 4.51 & \underline{0.18} & \underline{5.79} & \underline{89.74}
    & \underline{0.19} & 4.06 & \underline{0.22} & 4.74 & \underline{93.75}
    & 0.24 & 5.38 & 3.33 & 38.23 & 64.19 & \underline{3.17} \\
    UGP
    & 0.18 & 4.95 & 0.21 & 6.96 & 80.99
    & 0.23 & 3.90 & 0.27 & \underline{4.68} & 92.41
    & 0.24 & 5.73 & \underline{0.37} & 10.03 & 70.97 & 3.80 \\
    \addlinespace[2pt]
    PRISM (Ours)
    & \textbf{0.12} & \textbf{2.26} & \textbf{0.13} & \textbf{2.95} & \textbf{95.62}
    & \textbf{0.13} & \textbf{2.12} & \textbf{0.17} & \textbf{2.75} & \textbf{94.42}
    & \textbf{0.14} & \underline{2.17} & \textbf{0.21} & \textbf{3.60} & \textbf{93.55} & \textbf{1.07} \\
    \midrule
    \multicolumn{17}{c}{\textbf{KITTI \& LaRotKITTI}} \\
    \midrule
    FCGF
    & 0.26 & 5.89 & 0.29 & 7.98 & 83.21
    & 0.34 & 7.23 & 26.93 & 483.26 & 19.84
    & -- & -- & 146.46 & 971.74 & 0.00 & 8.43 \\
    Predator
    & 0.32 & 6.18 & 0.34 & 7.43 & 79.20
    & 0.50 & 6.56 & 33.68 & 667.52 & 4.55
    & 0.32 & 6.65 & 16.00 & 166.67 & 30.56 & 8.50 \\
    CoFiNet
    & 0.31 & 6.32 & 0.36 & 8.14 & 73.47
    & 0.31 & 6.86 & 1.71 & 32.13 & 38.54
    & 0.31 & 6.31 & 1.75 & 84.17 & 31.75 & 7.13 \\
    BUFFER
    & 0.22 & 5.61 & 0.22 & 6.41 & 90.08
    & \underline{0.19} & 6.06 & 0.27 & 10.11 & 80.65
    & 0.13 & 4.96 & 1.68 & 83.50 & \underline{40.08} & 4.47 \\
    GeoTrans
    & 0.19 & 5.04 & 0.19 & 5.62 & 94.08
    & 0.26 & 5.77 & 21.11 & 577.20 & 20.33
    & 0.18 & 4.48 & 10.18 & 132.47 & 35.71 & 4.93 \\
    PARE
    & 0.20 & 4.03 & 0.20 & 4.63 & 97.14
    & 0.34 & 6.31 & 36.63 & 953.49 & 12.36
    & 0.24 & 5.99 & 19.27 & 178.97 & 23.41 & 6.63 \\
    UMEReg
    & \underline{0.09} & \textbf{3.68} & \underline{0.15} & 12.81 & 80.53
    & \textbf{0.05} & \textbf{1.71} & \underline{0.19} & \underline{6.78} & 90.24
    & \underline{0.04} & \underline{3.13} & \underline{1.67} & 85.43 & 36.90 & \underline{3.13} \\
    DFAT
    & 0.17 & 4.22 & 0.17 & \underline{4.54} & \underline{97.90}
    & 0.50 & 6.13 & 54.28 & 1381.47 & 3.74
    & 0.34 & 5.07 & 15.24 & 165.73 & 31.35 & 6.33 \\
    UGP
    & 0.21 & 5.28 & 0.21 & 6.50 & 85.50
    & 0.22 & 3.46 & 0.30 & 7.13 & \underline{91.87}
    & 0.15 & 3.76 & \underline{1.67} & \underline{83.17} & 31.35 & 4.27 \\
    \addlinespace[2pt]
    PRISM (Ours)
    & \textbf{0.08} & \underline{3.82} & \textbf{0.08} & \textbf{4.06} & \textbf{99.05}
    & \textbf{0.05} & \underline{2.04} & \textbf{0.15} & \textbf{5.73} & \textbf{92.52}
    & \textbf{0.03} & \textbf{2.29} & \textbf{1.64} & \textbf{81.23} & \textbf{44.05} & \textbf{1.17} \\
    \bottomrule
  \end{tabular}}
  \caption{Rotation-binned registration performance on nuScenes \& LaRotNuScenes and KITTI \& LaRotKITTI under the stringent error thresholds $(1^\circ,\,10\,\mathrm{cm})$. RRE and RTE are computed over successfully registered pairs, whereas RRE* and RTE* are averaged over all pairs in each rotation bin. Best and second-best results are bold and underlined, respectively.}
  \label{tab:sup:rotation_range_results}
\end{table*}

\subsection{LaRot Benchmarks and Statistics}
\label{sec:sup:benchmark_rotation_statistics}

\begin{figure}[t]
    \centering
    \includegraphics[
        trim={0.0cm 1cm 8cm 1cm},
        clip,
        page=1,
        width=\linewidth
    ]{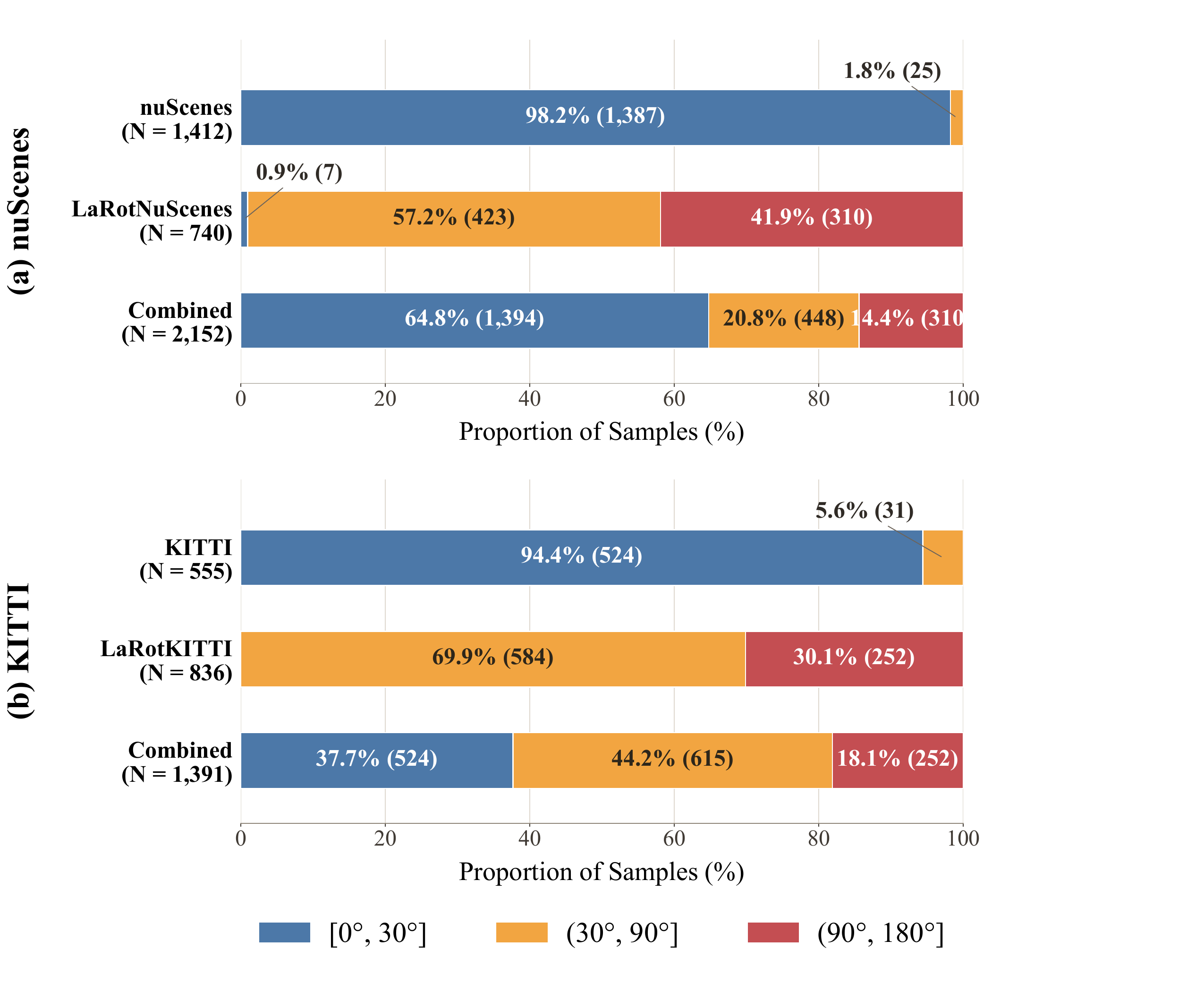}
    \caption{Distribution of test point cloud pairs across rotation ranges for (a) nuScenes and LaRotNuScenes and (b) KITTI and LaRotKITTI. The combined pools are used for the rotation-binned evaluation
    in~\cref{tab:sup:rotation_range_results}.
    }
    \label{fig:sup:rotation_bin_distribution}
\end{figure}

We preserve the standard training, validation, and test partitions of both datasets: nuScenes follows the official split of 700 training, 150 validation, and 150 test scenes, while KITTI Odometry also follows the official split, with sequences 00--05, 06--07, and 08--10 used for training, validation, and testing, respectively.
We construct LaRotNuScenes and LaRotKITTI as test-only benchmarks by sampling LiDAR scan pairs exclusively from the original test scenes or sequences, with an emphasis on pairs whose ground-truth relative rotations exceed $30^\circ$.
Thus, all models are trained and validated under the unchanged standard protocols~\cite{qin2022geometric, yao2024pare,zeng2025ugp} and directly evaluated on the LaRot benchmarks without retraining.

As shown in~\cref{fig:sup:rotation_bin_distribution}, the standard nuScenes and KITTI test sets are heavily biased toward small rotations: $98.2\%$ and $94.4\%$ of their pairs fall within $[0^\circ,30^\circ]$, and neither contains rotations above $90^\circ$. Consequently, evaluation on standard test sets provides limited assessment of models' robustness to large rotations. In contrast, LaRotNuScenes and LaRotKITTI concentrate on the underrepresented range of $(30^\circ,180^\circ]$, with $41.9\%$ and $30.1\%$ of their pairs, respectively, exhibiting extreme rotations above $90^\circ$.
Combining each standard test set with its LaRot extension substantially broadens the rotation coverage.
To assess sensitivity to rotation magnitude, we partition each combined pool into small ($[0^\circ,30^\circ]$), large ($(30^\circ,90^\circ]$), and extreme ($(90^\circ,180^\circ]$) rotation ranges based on the ground-truth relative rotation.
The combined nuScenes pool contains $64.8\%$, $20.8\%$, and $14.4\%$ of pairs in these three ranges, while the corresponding proportions for KITTI are $37.7\%$, $44.2\%$, and $18.1\%$.

\subsection{Rotation-binned Evaluation}
\label{rotation-binned evaluation}

\Cref{tab:sup:rotation_range_results} reports the rotation-binned evaluation of all methods using the same models trained under the standard protocols.
It assesses whether registration accuracy and reliability are maintained as test rotations increasingly depart from the rotation distribution dominating the training data.

On nuScenes and LaRotNuScenes, PRISM achieves stable performance across increasing rotation magnitudes. From the large- ($(30^\circ,90^\circ]$) to extreme-rotation range($(90^\circ,180^\circ]$), its RR decreases only
from $94.42\%$ to $93.55\%$, while its RRE and RTE remain within $0.13^\circ$--$0.14^\circ$ and $2.12$--$2.17\,\mathrm{cm}$.
In contrast, DFAT and UGP, the two strongest baselines in the large-rotation range, suffer substantial RR drops of $29.56$ and $21.44$ percentage points when moving to the extreme-rotation range.
Under extreme rotations, PRISM surpasses the second-best BUFFER by $8.39$ percentage points in RR and reduces its all-pair RRE* and RTE* by $43.2\%$ and $49.9\%$, respectively. Although UMEReg obtains a lower RTE among successful registrations, its RR drops to $25.48\%$, resulting in substantially larger all-pair errors.
It demonstrates that PRISM achieves a stronger balance between pose accuracy and registration reliability under extreme rotations.

The results on KITTI and LaRotKITTI show similar trends, while extreme rotation ranges remain a challenge for all methods.
PRISM achieves the highest RRs of $99.05\%$, $92.52\%$, and $44.05\%$ across the three rotation ranges. For rotations above $90^\circ$, all competing methods fall below $41\%$ RR, whereas PRISM retains $44.05\%$, exceeding the runner-up BUFFER by $3.97$ percentage points. Moreover, PRISM achieves the best RRE, RTE, RRE*, and RTE* in this range, demonstrating better pose accuracy under extreme rotations.

Overall, PRISM achieves the highest RR and the lowest all-pair RRE* and RTE* across all six rotation-binned settings, together with the best average ranks of $1.07$ and $1.17$ on the two benchmark families.
These prove that the advantages of PRISM are not limited to the small rotations that dominate the standard benchmarks.
Instead, PRISM consistently preserves accurate and reliable registration as the relative rotation increases, demonstrating strong generalization to underrepresented large and extreme rotations.

\begin{table}[t]
\centering
\setlength{\tabcolsep}{5pt}
\renewcommand{\arraystretch}{1.0}
\resizebox{\columnwidth}{!}{\begin{tabular}{@{}l|c|cc@{}}
\toprule
\textbf{Method} &
\textbf{Estimator} &
\textbf{RR (\%)} $\uparrow$ &
\textbf{IR (\%)} $\uparrow$ \\
\midrule

FCGF~\citetext{\citetalias{choy2019fcgf}~\citeyear{choy2019fcgf}}
& \multirow{10}{*}{\shortstack{RANSAC\\50k}}
& 85.1 & 56.8 \\
D3Feat~\cite{bai2020d3feat}
& & 81.6 & 39.0 \\
SpinNet~\cite{ao2021spinnet}
& & 88.6 & 47.5 \\
Predator~\cite{huang2021predator}
& & 89.0 & 58.0 \\
CoFiNet~\cite{yu2021cofinet}
& & 89.3 & 49.8 \\
RIGA~\cite{yu2024riga}
& & 89.3 & 68.5 \\
RoITr~\cite{yu2023RoITr}
& & 91.9 & 82.6 \\
RoReg~\cite{wang2023roreg}
& & 92.9 & 81.6 \\
BUFFER~\cite{ao2023buffer}
& & 92.9 & -- \\
PEAL~\cite{yu2023peal}
& & 94.2 & 74.8 \\

\midrule

GeoTrans~\cite{qin2022geometric}
& \multirow{5}{*}{\shortstack{Weighted\\SVD}}
& 91.5 & 71.9 \\
DCATr~\cite{chen2024DCATr}
& & 92.1 & 76.5 \\
UMEReg~\citetext{\citetalias{haitman2024umeregrobust}~\citeyear{haitman2024umeregrobust}}
& & 93.4 & 79.7 \\
PARE-Net~\cite{yao2024pare}
& & 95.0 & 73.6 \\
DFAT~\cite{fu2025DFAT}
& & 94.9 & -- \\

\midrule

PRISM (Ours)
& MHP + SRR
& \textbf{95.9} & \textbf{95.4} \\

\bottomrule
\end{tabular}}
\caption{Registration Recall (RR) and Inlier Ratio (IR) on the indoor 3DMatch benchmark. A dash indicates that the corresponding IR result was not reported in the original paper.}
\label{tab:3dmatch_rr_ir}
\end{table}

\begin{table}[t!]
\centering
\setlength{\tabcolsep}{4pt}
\renewcommand{\arraystretch}{1.0}
\resizebox{\columnwidth}{!}{\begin{tabular}{@{}l|cc|cc|cc@{}}
\toprule
\multirow{2}{*}{\textbf{Method}}
& \multicolumn{2}{c|}{$\boldsymbol{>90^\circ}$}
& \multicolumn{2}{c|}{$\boldsymbol{>120^\circ}$}
& \multicolumn{2}{c}{$\boldsymbol{>150^\circ}$} \\
\cmidrule(lr){2-3}
\cmidrule(lr){4-5}
\cmidrule(lr){6-7}
& IR(\%)~$\uparrow$ & RR(\%)~$\uparrow$
& IR(\%)~$\uparrow$ & RR(\%)~$\uparrow$
& IR(\%)~$\uparrow$ & RR(\%)~$\uparrow$ \\
\midrule

GeoTrans
& 52.2 & 89.8
& 32.5 & 61.5
& 6.5  & 0.0 \\

BUFFER
& 26.9 & 83.7
& 17.4 & 53.9
& 4.4  & 0.0 \\

PARE-Net
& 56.4 & 87.8
& 42.2 & 69.2
& 9.7  & 0.0 \\

DFAT
& 12.8 & 93.9
& 10.7 & 92.3
& 9.6  & 75.0 \\

PRISM (Ours)
& \textbf{70.4} & \textbf{98.0}
& \textbf{66.4} & \textbf{100.0}
& \textbf{62.0} & \textbf{100.0} \\

\bottomrule
\end{tabular}}
\caption{Inlier Ratio (IR) and Registration Recall (RR) on 3DMatch-LR under increasingly large relative rotations. 3DMatch-LR denotes subsets of 3DMatch whose ground-truth relative rotations strictly exceed $90^\circ$, $120^\circ$, or $150^\circ$.}
\label{tab:largerotation}
\end{table}

\begin{table*}[t]
\centering
\setlength{\tabcolsep}{4pt}
\renewcommand{\arraystretch}{1.0}
\resizebox{\textwidth}{!}{\begin{tabular}{l|ccccc|ccc|ccc|ccc|ccc}
\toprule
& \multirow{2}{*}{PQA}
& \multicolumn{3}{c}{MHP}
& \multirow{2}{*}{SRR}
& \multicolumn{3}{c|}{\textbf{nuScenes}}
& \multicolumn{3}{c|}{\textbf{LaRotNuScenes}}
& \multicolumn{3}{c|}{\textbf{KITTI}}
& \multicolumn{3}{c}{\textbf{LaRotKITTI}} \\

\cmidrule(lr){3-5}
\cmidrule(lr){7-9}
\cmidrule(lr){10-12}
\cmidrule(lr){13-15}
\cmidrule(lr){16-18}

&
& -P & -S & -G &
& RRE~$\downarrow$ & RTE~$\downarrow$ & RR~$\uparrow$
& RRE~$\downarrow$ & RTE~$\downarrow$ & RR~$\uparrow$
& RRE~$\downarrow$ & RTE~$\downarrow$ & RR~$\uparrow$
& RRE~$\downarrow$ & RTE~$\downarrow$ & RR~$\uparrow$ \\

\midrule

1) &  & \checkmark &  &  &
   & 0.22 & 4.08 & 84.77
   & 0.25 & 4.52 & 71.76
   & 0.18 & 3.79 & 87.03
   & 0.19 & 4.19 & 65.07 \\

2) & \checkmark &  & \checkmark &  &
   & 0.20 & 3.93 & 91.86
   & 0.22 & 4.19 & 88.38
   & 0.19 & 3.91 & 87.03
   & 0.18 & 4.12 & 64.71 \\

3) & \checkmark & \checkmark & \checkmark &  &
   & 0.20 & 3.92 & 92.00
   & 0.22 & 4.19 & 88.65
   & 0.18 & 3.84 & 90.27
   & 0.18 & 4.08 & 69.38 \\

4) & \checkmark & \checkmark & \checkmark & \checkmark &
   & 0.19 & 3.85 & 92.99
   & 0.20 & 4.14 & 92.70
   & 0.18 & \textbf{3.76} & 94.05
   & 0.17 & 4.04 & 78.83 \\

5) & \checkmark & \checkmark & \checkmark & \checkmark & \checkmark
   & \textbf{0.12} & \textbf{2.26} & \textbf{95.61}
   & \textbf{0.13} & \textbf{2.14} & \textbf{94.05}
   & \textbf{0.09} & 3.89 & \textbf{94.95}
   & \textbf{0.05} & \textbf{2.01} & \textbf{80.38} \\

\midrule
\bottomrule
\end{tabular}}
\caption{Ablation study on the proposed components:
Prompt-Queried Aggregation (PQA), Multi-Scale Hypothesis Proposer (MHP), and Super-Resolution Refinement (SRR).
`-P', `-S', and `-G' denote the point-wise, patch-wise, and global hypothesis proposers in MHP.
RRE and RTE are computed over successfully registered pairs.
}
\label{sup:tab:ablation_study}
\end{table*}

\subsection{Indoor Registration Evaluation}

Although PRISM primarily targets outdoor point cloud registration, we further evaluate its applicability to indoor scenes under both standard and large-rotation settings. \Cref{tab:3dmatch_rr_ir} compares registration recall (RR) and inlier ratio (IR) on the 3DMatch benchmark~\cite{zeng20173dmatch}. As can be seen, PRISM achieves the highest RR of $95.9\%$ and IR of $95.4\%$, outperforming the strongest baselines by $0.9$ and $12.8$ percentage points, respectively. These results demonstrate that PRISM can construct reliable correspondences and restore accurate alignments in indoor environments.

To evaluate the robustness of compared models to severe rotations, we further derive three 3DMatch-LR subsets from the original 3DMatch test set, instead of building a separate LaRot3DMatch benchmark.
Specifically, we retain test pairs whose ground-truth relative rotations exceed $90^\circ$, $120^\circ$, and $150^\circ$.
As shown in~\cref{tab:largerotation}, GeoTrans, BUFFER, and PARE-Net degrade sharply as the rotation threshold increases, with none successfully registering any pair in the $>150^\circ$ subset. Although DFAT exhibits stronger robustness, its RR decreases from $93.9\%$ to $75.0\%$. In contrast, PRISM achieves RRs of $98.0\%$, $100.0\%$, and $100.0\%$ across the three splits, surpassing the strongest baseline by $4.1$, $7.7$, and $25.0$ percentage points, respectively.
Overall, the results on 3DMatch and its large-rotation subsets provide complementary evidence that
PRISM remains effective on the evaluated indoor pairs, particularly those with severe rotational discrepancies.

\subsection{Extended Ablation Study}

\Cref{sup:tab:ablation_study} provides a complete ablation on the
standard and LaRot benchmarks and further separates the point- and
patch-level hypotheses within MHP.
Compared with the point-level baseline in row 1, the PQA
patch-level hypothesis (MHP-S) in row 2 improves RR by $7.09$ and
$11.22$ percentage points on nuScenes and LaRotNuScenes, respectively,
while remaining comparable on KITTI and LaRotKITTI.
This difference may be due to the fact that the denser KITTI scans provide more
reliable fine-grained point evidence, thus reducing the relative advantage
of patch-level aggregation.
Nevertheless, combining MHP-P and MHP-S in row 3 consistently improves
RR across all four benchmarks, with particularly clear gains of $3.24$
and $4.67$ percentage points on KITTI and LaRotKITTI.
This proves that robust patch-level geometry and fine-grained
point-level evidence are complementary.

Adding the global hypothesis (MHP-G) further improves RR, with larger
gains on LaRotNuScenes and LaRotKITTI ($4.05$ and $9.45$ percentage
points) than on their standard counterparts ($0.99$ and $3.78$
percentage points), highlighting the importance of global structural
consistency under large rotations.
SRR then primarily enhances pose precision, reducing RRE and RTE by
$35.0\%$ and $48.3\%$ on LaRotNuScenes, and by $70.6\%$ and $50.2\%$
on LaRotKITTI, respectively, while further improving RR.

Overall, the proposed components narrow the standard-to-LaRot RR gap from
$7.61$ to $1.56$ percentage points for nuScenes and from $21.96$ to
$14.57$ percentage points for KITTI.
The complete model consequently achieves the lowest RRE and highest RR
across all four benchmarks, confirming the complementary contributions
of PQA, MHP, and SRR to robust and accurate large-rotation registration.

\begin{table}[t!]
\centering
\renewcommand{\arraystretch}{1.15}
\setlength{\tabcolsep}{3pt}
\resizebox{\columnwidth}{!}{\begin{tabular}{l|cccccc}
\toprule
Setting & Time (s) & \#Corr. & RRE ($^\circ$)~$\downarrow$ & RTE (cm)~$\downarrow$ & IR (\%)~$\uparrow$ & RR (\%)~$\uparrow$ \\ \midrule
\multicolumn{7}{c}{nuScenes} \\ \midrule
w/o SRR    & 0.527 & 7484  & 0.186 & 3.86 & 35.76 & 93.06 \\
+ 50\% SRR & 0.543 & 8825  & 0.118 & 3.05 & 86.88 & 94.48 \\
+ SRR      & 0.545 & 11732 & \textbf{0.117} & \textbf{2.25} & \textbf{90.11} & \textbf{95.61} \\
\midrule
\multicolumn{7}{c}{KITTI} \\ \midrule
w/o SRR    & 0.465 & 7546  & 0.182 & \textbf{3.76} & 42.80 & 94.05 \\
+ 50\% SRR & 0.515 & 14261 & 0.095 & 3.89 & 91.86 & 94.77 \\
+ SRR      & 0.524 & 21166 & \textbf{0.086} &{3.88} & \textbf{94.37} & \textbf{94.95} \\
\midrule
\multicolumn{7}{c}{LaRotNuScenes} \\ \midrule
w/o SRR    & 0.571 & 8215  & 0.197 & 4.14 & 33.36 & 92.70 \\
+ 50\% SRR & 0.592 & 9610  & \textbf{0.127} & 2.94 & 86.33 & 91.76 \\
+ SRR      & 0.593 & 12756 & 0.134 & \textbf{2.14} & \textbf{89.66} & \textbf{94.05} \\
\midrule
\multicolumn{7}{c}{LaRotKITTI} \\ \midrule
w/o SRR    & 0.535 & 8209  & 0.170 & 4.04 & 29.39 & 78.83 \\
+ 50\% SRR & 0.610 & 17451 & 0.057 & 2.73 & 77.84 & \textbf{80.38} \\
+ SRR      & 0.623 & 26132 & \textbf{0.045} & \textbf{2.01} & \textbf{80.71} & \textbf{80.38} \\
\bottomrule
\end{tabular}}
\caption{
Efficiency and registration performance of PRISM with different fractions of the correspondences constructed by the Super-Resolution Refinement (SRR).
``\#Corr.'' indicates the number of correspondences. RTE is reported in centimeters, while IR and RR are in percentages. The best registration result in each benchmark is highlighted in bold.
}
\label{tab:sup.SRR Efficiency}
\vspace{-4pt}
\end{table}

\begin{table*}[t]
\centering
\setlength{\tabcolsep}{2.5pt}
\renewcommand{\arraystretch}{1}
\resizebox{0.99\textwidth}{!}{\begin{tabular}{@{}l|rrrrr|rrrrr@{}}
\toprule
\multirow{2}{*}{\textbf{Method}}
& \multicolumn{5}{c|}{\textbf{LaRotNuScenes}}
& \multicolumn{5}{c}{\textbf{LaRotKITTI}} \\
\cmidrule(lr){2-6}\cmidrule(lr){7-11}
& RRE $\downarrow$ & RTE $\downarrow$ & RRE* $\downarrow$ & RTE* $\downarrow$ & RR $\uparrow$
& RRE $\downarrow$ & RTE $\downarrow$ & RRE* $\downarrow$ & RTE* $\downarrow$ & RR $\uparrow$ \\
\midrule
FCGF ($\Diamond$)
& 0.37 & 6.48 & 77.77 & 853.24 & 21.76
& 0.34 & 7.21 & 63.09 & 630.34 & 14.47 \\
+ SRR
& 0.34$^{-0.03}$ & 6.07$^{-0.42}$ & 78.59$^{+0.82}$ & 845.99$^{-7.25}$ & 35.27$^{+13.51}$
& 0.27$^{-0.07}$ & 5.88$^{-1.34}$ & 64.99$^{+1.91}$ & 592.58$^{-37.75}$ & 26.32$^{+11.84}$ \\
\midrule
Predator ($\triangle$)
& 0.49 & 6.79 & 2.35 & 27.17 & 28.92
& 0.35 & 6.65 & 29.57 & 540.18 & 11.72 \\
+ SRR
& 0.38$^{-0.11}$ & 5.57$^{-1.22}$ & 1.64$^{-0.70}$ & 20.00$^{-7.17}$ & 65.68$^{+36.76}$
& 0.27$^{-0.08}$ & 4.76$^{-1.88}$ & 29.21$^{-0.36}$ & 536.33$^{-3.85}$ & 18.06$^{+6.34}$ \\
\midrule
BUFFER ($\triangle$)
& 0.31 & 5.54 & 0.36 & 6.96 & 85.41
& 0.17 & 5.86 & 0.67 & 31.48 & 70.45 \\
+ SRR
& 0.25$^{-0.05}$ & 4.11$^{-1.43}$ & 0.29$^{-0.06}$ & 5.06$^{-1.91}$ & 93.51$^{+8.11}$
& 0.12$^{-0.05}$ & 3.76$^{-2.09}$ & 0.63$^{-0.04}$ & 29.28$^{-2.19}$ & 79.07$^{+8.61}$ \\
\midrule
GeoTrans ($\Diamond$)
& 0.24 & 4.11 & 4.21 & 36.63 & 74.59
& 0.21 & 5.20 & 18.56 & 463.49 & 24.76 \\
+ SRR
& 0.24$^{-0.00}$ & 3.56$^{-0.56}$ & 4.16$^{-0.05}$ & 34.85$^{-1.78}$ & 82.30$^{+7.70}$
& 0.18$^{-0.04}$ & 4.43$^{-0.77}$ & 18.44$^{-0.12}$ & 460.31$^{-3.18}$ & 33.37$^{+8.61}$ \\
\midrule
DFAT ($\Diamond$)
& 0.21 & 4.49 & 1.52 & 18.77 & 81.35
& 0.35 & 5.18 & 44.48 & 1065.14 & 11.12 \\
+ SRR
& 0.21$^{+0.00}$ & 3.59$^{-0.91}$ & 1.50$^{-0.02}$ & 17.05$^{-1.72}$ & 89.59$^{+8.24}$
& 0.27$^{-0.08}$ & 4.21$^{-0.97}$ & 44.39$^{-0.09}$ & 1063.00$^{-2.13}$ & 13.88$^{+2.75}$ \\
\midrule
UGP ($\Diamond$)
& 0.23 & 4.52 & 0.31 & 6.89 & 83.51
& 0.20 & 3.46 & 0.69 & 29.22 & 75.96 \\
+ SRR
& 0.23$^{-0.00}$ & 3.67$^{-0.85}$ & 0.28$^{-0.03}$ & 5.44$^{-1.45}$ & 90.68$^{+7.16}$
& 0.15$^{-0.05}$ & 2.86$^{-0.61}$ & 0.65$^{-0.04}$ & 28.53$^{-0.69}$ & 78.35$^{+2.39}$ \\
\midrule
PRISM ($\Diamond$, Ours)
& 0.20 & 4.14 & 0.47 & 5.85 & 92.70
& 0.17 & 4.04 & 0.67 & 29.64 & 78.83 \\
+ SRR
& \textbf{0.13}$^{-0.07}$ & \textbf{2.14}$^{-2.00}$ & \textbf{0.19}$^{-0.28}$ & \textbf{3.10}$^{-2.74}$ & \textbf{94.05}$^{+1.35}$
& \textbf{0.05}$^{-0.12}$ & \textbf{2.01}$^{-2.03}$ & \textbf{0.57}$^{-0.10}$ & \textbf{27.61}$^{-2.03}$ & \textbf{80.38}$^{+1.55}$ \\
\bottomrule
\end{tabular}}
\caption{
A plug-and-play evaluation of super-resolution refinement (SRR) on six representative baselines on the LaRotNuScenes and LaRotKITTI datasets, with a strict threshold of $(1^\circ, 10\,\mathrm{cm})$. $\triangle$ and $\Diamond$ represent the keypoint-based method and the keypoint-free method. ``+SRR'' indicates applying SRR to the baseline without additional fine-tuning. RRE, RTE, and RR are reported in degrees, centimeters, and percentages. Numerical superscripts indicate changes relative to the corresponding baseline.
}
\label{tab:sup:plug_and_play_srr}
\vspace{-4pt}
\end{table*}

\subsection{Efficiency and Effectiveness of SRR}

\Cref{tab:sup.SRR Efficiency} evaluates the computational overhead and performance gains that the proposed Super-Resolution Refinement (SRR) module brings to PRISM on nuScenes, KITTI, LaRotNuScenes, and LaRotKITTI.
In four benchmark tests, SRR only slightly increased the runtime by $18$--$88\,\mathrm{ms}$, while achieving significant improvements in correspondence quality and registration accuracy.
With an average overhead of approximately $47\,\mathrm{ms}$, SRR expands the correspondence set by $1.6$--$3.2$ times.
More importantly, SRR improved IR by 51.3–56.3 percentage points and RR by 0.90–2.55 percentage points across all benchmarks.
It consistently reduces RRE, with the largest improvement on LaRotKITTI, from $0.170^\circ$ to $0.045^\circ$. RTE is reduced by $41.7\%$, $48.3\%$, and $50.2\%$ on nuScenes, LaRotNuScenes, and LaRotKITTI, respectively, while remaining comparable on KITTI.
These results demonstrate that SRR significantly improves correspondence quality and pose accuracy with minimal computational overhead.

\Cref{tab:sup.SRR Efficiency} further compares the performance of PRISM using 50\% and fully reconstructed sub-voxel correspondences.
Even with only $50\%$ of the correspondences, SRR increases IR to $77.84\%$--$91.86\%$ and substantially reduces RRE/RTE across all four benchmarks.
Expanding to the full set increases the correspondence by 33\%-50\%, with a maximum increase in latency of $13\,\mathrm{ms}$.
Full SRR further improves IR by $2.51$--$3.33$ percentage points,
and achieves the highest RR across all benchmarks.
These results indicate that the additional sub-voxel correspondences remain informative, while the introduced additional latency is negligible.

\subsection{Plug-and-Play Generalization of SRR  }

To further assess the generalization ability of the proposed Super-Resolution Refinement (SRR) strategy, we integrate it into six representative registration pipelines, FCGF, Predator, BUFFER, GeoTransformer, DFAT, and UGP, and evaluate them on LaRotNuScenes and LaRotKITTI. These methods are selected to cover diverse registration paradigms: Predator and BUFFER are keypoint-based methods, whereas FCGF, GeoTransformer, DFAT, and UGP are keypoint-free methods. Moreover,
FCGF adopts a single-stage pipeline, while DFAT and UGP follow a two-stage paradigm from coarse to fine.
Since SRR is non-learnable and contains no trainable parameters, no additional fine-tuning is required.

As shown in~\cref{tab:sup:plug_and_play_srr}, SRR improves registration recall for every baseline on both benchmarks while generally reducing pose errors. Predator obtains the largest gain on LaRotNuScenes, with RR increasing by $36.76$ percentage points, while FCGF achieves the largest gain on LaRotKITTI, improving RR by $11.84$ percentage points. BUFFER and GeoTransformer also benefit substantially, with RR gains of approximately $8$ percentage points on both benchmarks and clear reductions in RTE.
Improvements remain consistent for DFAT and UGP, although the RREs of GeoTransformer, DFAT, and UGP on LaRotNuScenes remain nearly unchanged.
Notably, even without SRR, PRISM achieves RR of 92.70\% and 78.83\% on LaRotNuScenes and LaRotKITTI, respectively, which is better than most SRR-enhanced baselines.
This demonstrates that PQA and MHP already provide strong robustness to large rotations, while SRR contributes complementary gains in pose accuracy and registration reliability.
In summary, these results verify both the broad transferability of SRR in heterogeneous registration processes and the complementary advantages of PQA, MHP, and SRR.

\begin{figure*}[tp]
    \centering
    \includegraphics[
        width=\textwidth
    ]{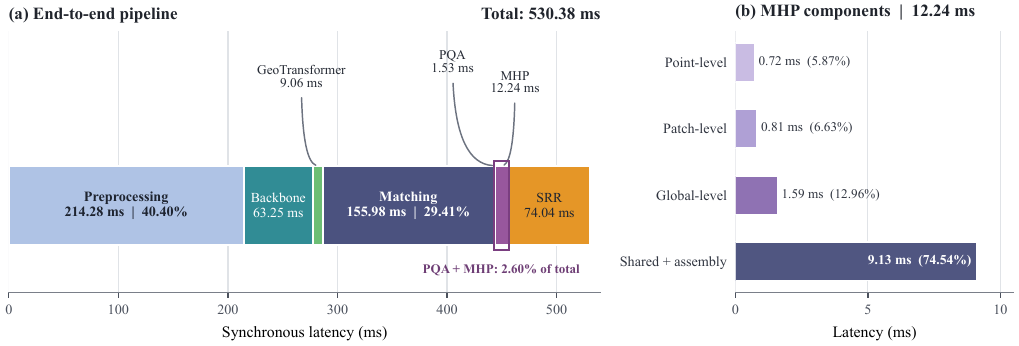}
    \caption{
        Module-wise runtime breakdown of PRISM on the KITTI test set. Results are averaged over 100 point-cloud pairs on an NVIDIA RTX 4090.
        The left panel reports the end-to-end latency, while the right panel details the computational cost of individual MHP components.
        PQA and MHP jointly account for only $2.60\%$ of the total runtime, which indicates that the proposed modules introduce negligible computational overhead.
    }
    \label{fig:runtime_breakdown}
\end{figure*}

\begin{figure*}[tp]
    \centering
    \includegraphics[{trim=0.3cm 14cm 0.3cm 14cm},clip,page=1, width=\linewidth]{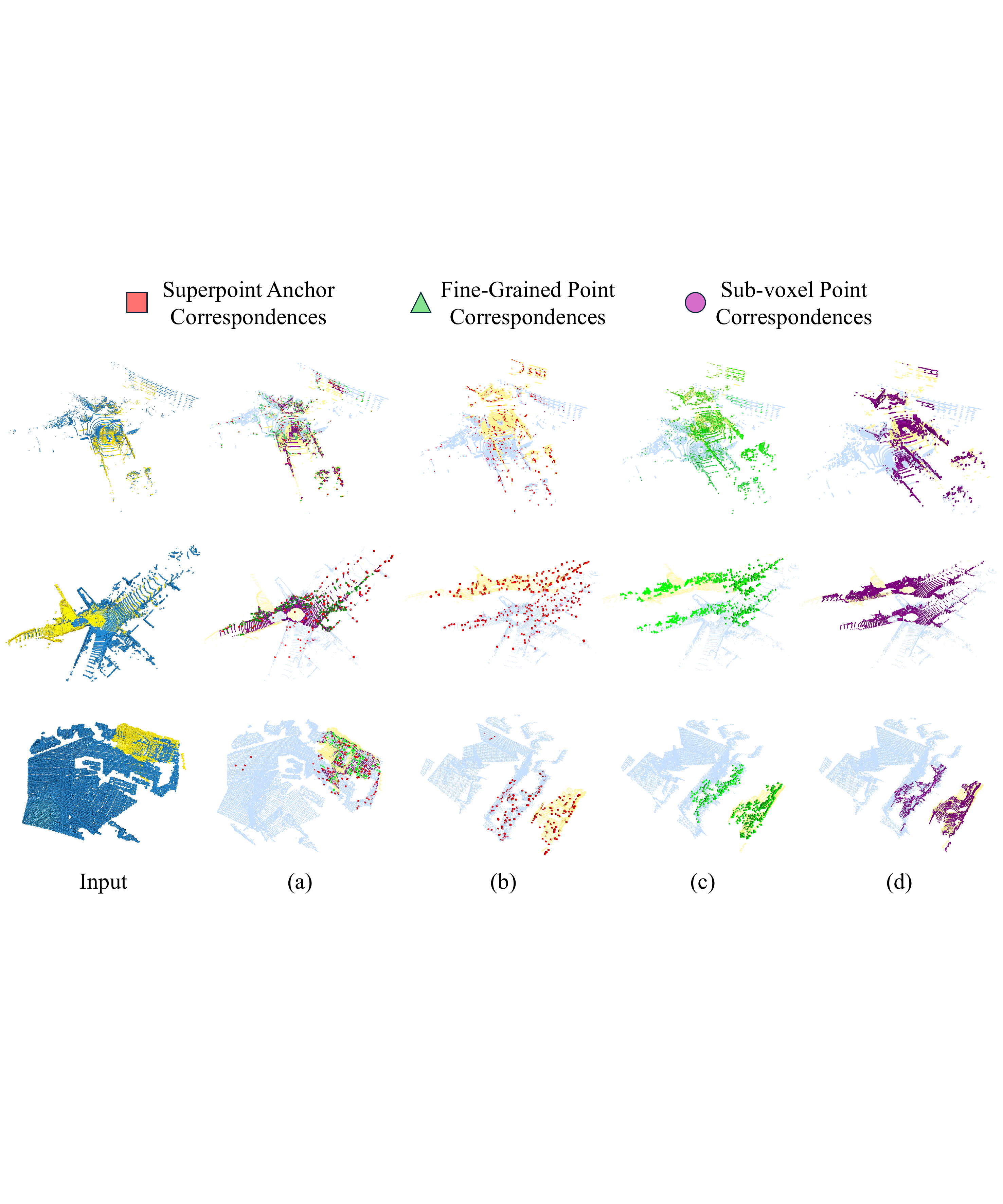}
    \caption{Visualization of the multi-scale correspondences constructed by PRISM on outdoor nuScenes (top), KITTI (middle) and indoor 3DMatch (bottom).
    (a) Point hierarchy constructed by PRISM. (b)--(d) Superpoint-anchor,
fine-grained, and sub-voxel correspondences, shown in red, green,
and purple, respectively.
    The superpoint anchors highlight dominant geometric structures, providing a coarse global outline of the scene.
    The fine-grained points capture more detailed local geometry and delineate the overlapping regions, in which the sub-voxel correspondences selectively reconstruct high-fidelity geometry.
    As the correspondence scale becomes finer, the correspondence density increases,
    forming a solid foundation for accurate registration.
    }
    \label{sup.Qualitative Results.SRR}
\end{figure*}

\subsection{End-to-End Runtime Analysis}

\Cref{fig:runtime_breakdown} illustrates the module-wise runtime breakdown of PRISM. We measure the end-to-end latency from data loading to final pose estimation on the KITTI test set using an NVIDIA RTX 4090.
PRISM takes an average of $530.38\,\mathrm{ms}$ per data pair. Preprocessing and matching account for the majority of the runtime, taking $214.28\,\mathrm{ms}$ and $155.98\,\mathrm{ms}$ respectively, totaling 69.81\% of the total latency. The backbone network and SRR consume another $63.25\,\mathrm{ms}$ and $74.04\,\mathrm{ms}$.
In comparison, the PQA and MHP modules require only $1.53\,\mathrm{ms}$ and $12.24\,\mathrm{ms}$, respectively, which together account for merely $2.60\%$ of the end-to-end runtime.
These results demonstrate that PQA and MHP introduce multi-scale geometric reasoning with limited computational overhead.

\section{Additional Visualization Results}

\cref{sup.Qualitative Results.SRR} visualizes the multi-scale correspondences constructed by PRISM.
At the coarse level, the superpoint anchor correspondences capture dominant geometric structures and provide a global outline of the scene, where the spatial consistency is inherently suitable for generating a global pose hypothesis.
The fine-grained points capture more detailed local geometry, and their correspondences delineate the overlapping regions, in which the sub-voxel correspondences further reconstruct high-fidelity geometry.
As shown in the figure, correspondence density increases naturally from superpoint anchors to sub-voxel correspondences.
This hierarchical concentration toward overlapping and geometrically informative areas forms a strong foundation for accurate registration.

\begin{figure*}[tp]
    \centering
    \includegraphics[trim={2.cm 0cm 2.cm 1cm},clip,page=1, width=1\linewidth]{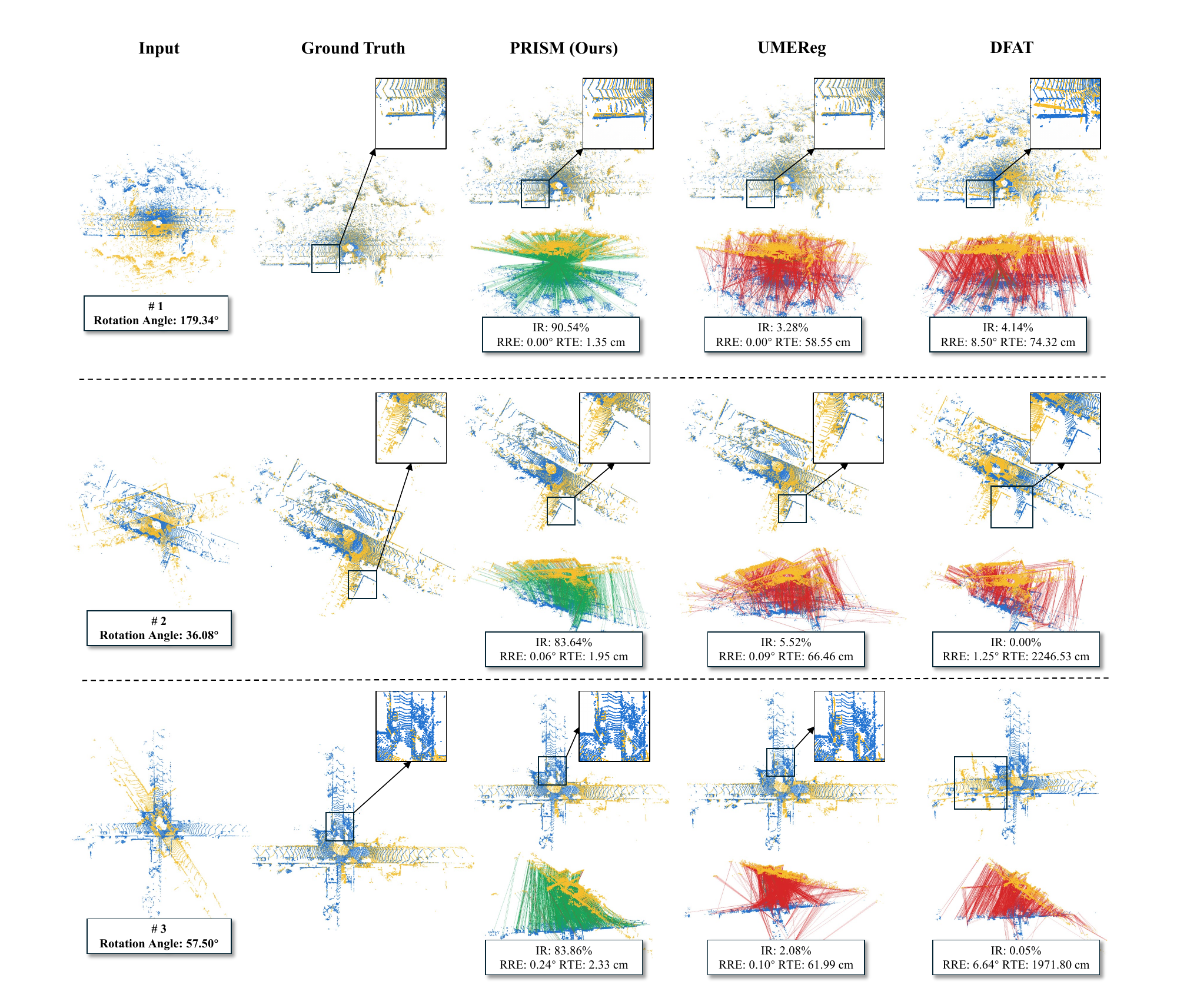}
    \caption{Qualitative comparison on three challenging LaRotKITTI pairs with large relative rotations.
    These columns display the input point cloud pair, the ground-truth alignment, and inference results from PRISM, UMEReg, and DFAT, along with the corresponding Inlier Ratio (IR) and pose errors (RRE/RTE).
    Green lines denote inlier correspondences, while red lines denote outliers.
    PRISM successfully registers all challenging pairs, including the near-$180^\circ$ case, with high IR and low pose errors, whereas both SOTA baselines fail.
    The magnified areas highlight that PRISM accurately aligns global scene structure and fine-grained local geometry, even with significant rotations.
    }
    \label{fig:sup:lorotkitti_visualization}
\end{figure*}

\Cref{fig:sup:lorotkitti_visualization} compares PRISM with UMEReg and DFAT on three challenging LaRotKITTI examples. Across all cases, PRISM achieves IRs of $83.64\%$--$90.54\%$, RREs below $0.25^\circ$, and RTEs below $2.4\,\mathrm{cm}$, whereas the IRs of both baselines remain at most $5.52\%$. In the near-$180^\circ$ case, PRISM obtains an IR of $90.54\%$ and translation error of only $1.35\,\mathrm{cm}$, while UMEReg and DFAT exhibit translation errors of $58.55\,\mathrm{cm}$ and $74.32\,\mathrm{cm}$, respectively. Although UMEReg sometimes recovers an accurate rotation, its consistently large RTE indicates substantial residual translation offsets, while DFAT suffers more severe pose failures.
As shown in the enlarged areas, PRISM accurately aligns thin structures and local geometric boundaries, whereas the competing methods leave visible residual offsets.
These demonstrate that PRISM can combine reliable correspondence mining with high-fidelity local alignment under challenging large rotation conditions.

\begin{figure*}[tp]
    \centering
    \includegraphics[trim={3.5cm 6cm 3.5cm 6cm},clip,page=1, width=1\linewidth]{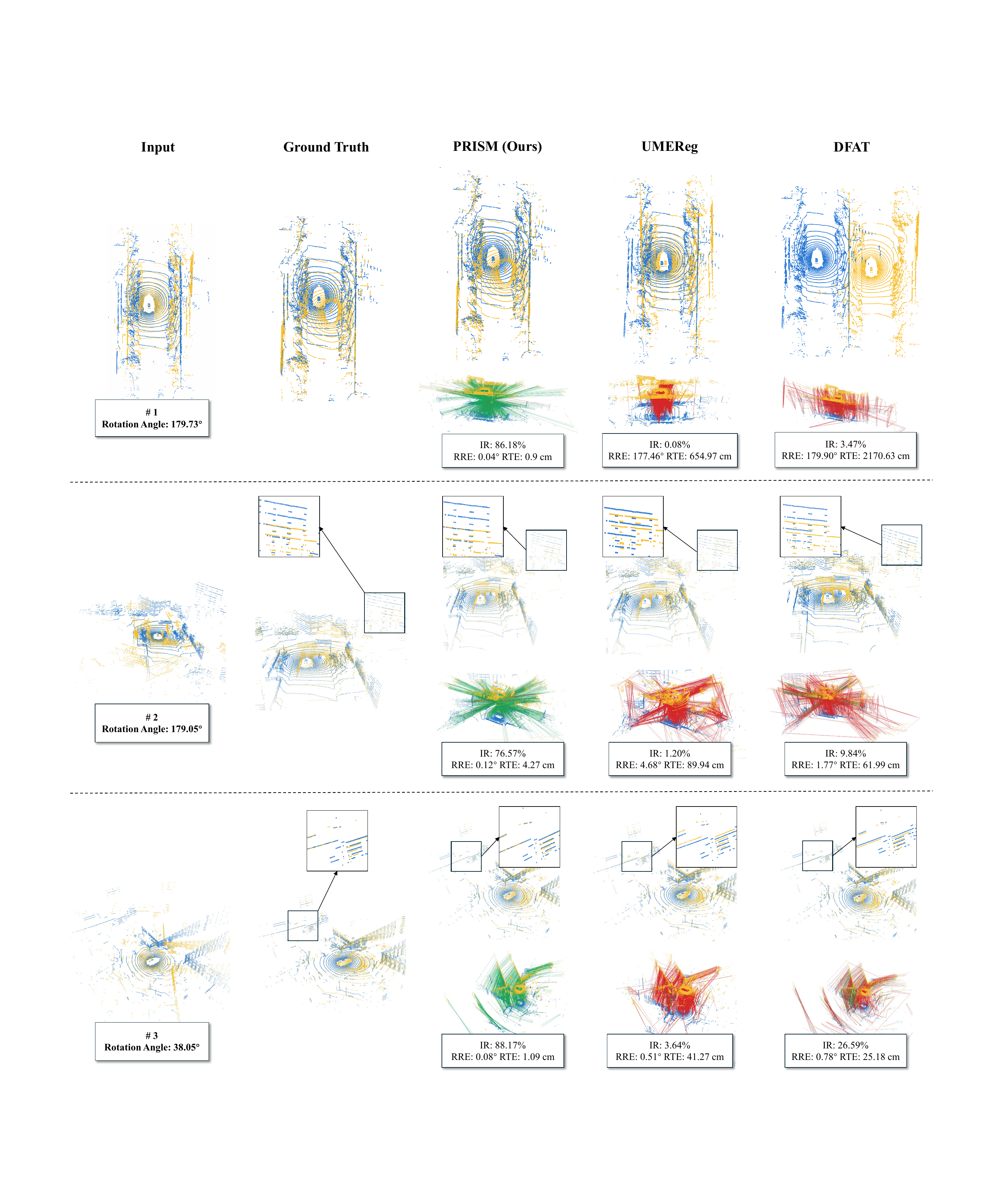}
    \caption{Qualitative comparison on three challenging LaRotNuScenes pairs with ground-truth relative rotations of $179.73^\circ$, $179.05^\circ$, and $38.05^\circ$ (top to bottom).
    These columns display the input point cloud pair, the ground-truth alignment, and inference results from PRISM, UMEReg, and DFAT, along with the corresponding Inlier Ratio (IR) and pose errors (RRE/RTE).
    Green lines denote inlier correspondences, while red lines denote outlier correspondences.
    PRISM successfully registers all pairs, including two near-$180^\circ$ cases, with high IR and low pose errors, whereas both baselines fail.
    The magnified areas further highlight PRISM's precise alignment of fine-grained local geometry.
    }
\label{fig:sup:qualitative_larotnuscenes}
\end{figure*}

\Cref{fig:sup:qualitative_larotnuscenes} further compares PRISM with UMEReg and DFAT on three challenging LaRotNuScenes examples. PRISM consistently achieves high IRs of $76.57\%$--$88.17\%$, with RREs below $0.13^\circ$ and RTEs below $4.3\,\mathrm{cm}$. In the first near-$180^\circ$ case, PRISM obtains an IR of $86.18\%$ and pose errors of only $0.04^\circ$ and $0.9\,\mathrm{cm}$, whereas both baselines produce RREs above $177^\circ$ and severe translation errors. PRISM also accurately registers the second near-$180^\circ$ pair, while UMEReg and DFAT retain RTEs of $89.94\,\mathrm{cm}$ and $61.99\,\mathrm{cm}$, respectively. Even in the $38.05^\circ$ case, the baselines exhibit substantial translation offsets despite relatively small RREs.

Compared with the relatively sparse LaRotNuScenes examples, the LaRotKITTI cases exhibit denser, more cluttered, and locally repetitive geometry in~\cref{fig:sup:lorotkitti_visualization}. Although such density provides richer geometric evidence, it can also increase correspondence ambiguity and make alignment under stringent thresholds more demanding. This qualitative difference is consistent with~\cref{tab:sup:rotation_range_results}, where all methods fall below $50\%$ RR in the extreme-rotation KITTI/LaRotKITTI bin $(90^\circ,180^\circ]$ under the stringent criterion of $(1^\circ,\,10\,\mathrm{cm})$. Nevertheless, PRISM maintains accurate local alignment in both environments, demonstrating robust correspondence estimation and high-fidelity pose recovery across diverse outdoor scenes and large relative rotations.

\bibliographystyle{aaai2027}
\bibliography{aaai2027}

\end{document}